\documentclass[10pt]{article}
\usepackage[letterpaper,textwidth=6.57in,textheight=9.35in,centering,footskip=28pt]{geometry}
\usepackage[authoryear,round]{natbib}
\makeatletter
\renewcommand{\section}{\@startsection{section}{1}{0pt}%
  {-11pt plus -2pt minus -2pt}{5pt plus 1pt minus 1pt}{\large\bfseries}}
\renewcommand{\subsection}{\@startsection{subsection}{2}{0pt}%
  {-8pt plus -1pt minus -1pt}{3pt plus 1pt minus 1pt}{\normalsize\bfseries}}
\renewcommand{\paragraph}{\@startsection{paragraph}{4}{0pt}%
  {-6pt plus -1pt minus -1pt}{-0.8em}{\normalsize\bfseries}}
\usepackage{color}
\definecolor{QluonBlue}{rgb}{0.02745,0.20784,0.48235}
\definecolor{QluonRed}{rgb}{0.76078,0.11373,0.23137}
\renewcommand{\maketitle}{%
  \begingroup
  \centering
  \setlength{\parskip}{0pt}%
  \vspace*{5pt}%
  {\LARGE\bfseries\color{QluonBlue}\@title\par}%
  \vspace{16pt}%
  {\large\@author\par}%
  \vspace{12pt}%
  \noindent\hbox to \linewidth{\hfil
    {\color{QluonBlue}\rule{0.36\linewidth}{0.7pt}}%
    {\color{QluonRed}\rule{0.10\linewidth}{1.7pt}}%
    {\color{QluonBlue}\rule{0.36\linewidth}{0.7pt}}\hfil}\par
  \endgroup
}
\renewenvironment{abstract}{%
  \par\addvspace{12pt}%
  {\centering\large\bfseries Abstract\par}%
  \vspace{2pt}%
  \setlength{\leftskip}{22pt}%
  \setlength{\rightskip}{22pt}%
  \setlength{\parindent}{0pt}%
  \fontsize{10}{12.5}\selectfont\noindent\ignorespaces
}{\par\addvspace{9pt}}
\makeatother
\usepackage{amsmath,amssymb,amsthm,booktabs,graphicx}
\usepackage[hidelinks]{hyperref}
\usepackage{url}
\hypersetup{
  pdftitle={Can an Optimizer Correct Its Own Mistakes? Why Better Predictions Do Not Always Lead to Better Training},
  pdfauthor={Anis Radianis},
  pdfsubject={During language model fine-tuning, an optimizer can use past prediction errors to refine its forecast of how much a training step will change loss. Does a more accurate forecast help it choose a better learning rate for the next step? Comparing entire training runs leaves this question open because one decision can change many later actions. We investigate this question in 135 matched pairs of 200-step runs with three language models on AG News. One run in each pair uses the original forecast and the other uses the corrected forecast. We test both forecasts at the same recorded states to identify the smallest set of corrections needed to reproduce the corrected run. Our proof assumes deterministic training, matched inputs and forecasts that affect training only through actions. Actions differed in 59 pairs. A single correction sufficed in 35 of them, even though 21 of those pairs differed at several steps. In this exploratory subset, a more accurate forecast led to higher primary validation loss in 3 of 17 cases. A less accurate forecast led to lower loss in 10 of 18. Eight pairs in each group improved on both validation sets. We also derived the minimum number of forecast choices that must differ to reproduce both runs. On the two larger models, one different choice sufficed in 33 of 42 pairs with different actions. Our central contribution is an exact test for when two completed runs reveal the effect of a single forecast choice on final loss. A forecast can correctly anticipate the effect of the current update and still lead the optimizer to choose a worse learning rate for the next one. Evaluating a correction therefore requires tracing which decision it changed and how that decision affected training.},
  pdfkeywords={machine learning, language model fine-tuning, adaptive learning rates, optimization, forecast correction, decision-focused evaluation, AG News},
  pdflang={en}
}
\ifdefined
\fi
\ifdefined\pdfinfoomitdate\pdfinfoomitdate=1\fi
\ifdefined\pdftrailerid\pdftrailerid{}\fi
\ifdefined\pdfsuppressptexinfo\pdfsuppressptexinfo=15\fi
\newtheorem{proposition}{Proposition}
\newcommand{\arr}[1]{\begingroup\small\renewcommand{\arraystretch}{#1}\setlength{\tabcolsep}{3pt}}
\newcommand{\etab}{\end{tabular*}\par\endgroup}
\title{Can an Optimizer Correct Its Own Mistakes?\\[4pt]
{\color{black}\Large\mdseries Why Better Predictions Do Not Always\\[-1pt]
Lead to Better Training}}
\author{\textbf{Anis Radianis}\\[2pt]{\normalsize\color{QluonBlue}Qluon}}
\date{}
\begin{document}
\maketitle
\begin{abstract}
During language model fine-tuning, an optimizer can use past prediction errors to refine its forecast of how much a training step will change loss. Does a more accurate forecast help it choose a better learning rate for the next step? Comparing entire training runs leaves this question open because one decision can change many later actions.

We investigate this question in 135 matched pairs of 200-step runs with three language models on AG News. One run in each pair uses the original forecast and the other uses the corrected forecast. We test both forecasts at the same recorded states to identify the smallest set of corrections needed to reproduce the corrected run. Our proof assumes deterministic training, matched inputs and forecasts that affect training only through actions.

Actions differed in 59 pairs. A single correction sufficed in 35 of them, even though 21 of those pairs differed at several steps. In this exploratory subset, a more accurate forecast led to higher primary validation loss in 3 of 17 cases. A less accurate forecast led to lower loss in 10 of 18. Eight pairs in each group improved on both validation sets.

We also derived the minimum number of forecast choices that must differ to reproduce both runs. On the two larger models, one different choice sufficed in 33 of 42 pairs with different actions.

Our central contribution is an exact test for when two completed runs reveal the effect of a single forecast choice on final loss. A forecast can correctly anticipate the effect of the current update and still lead the optimizer to choose a worse learning rate for the next one. Evaluating a correction therefore requires tracing which decision it changed and how that decision affected training.

\end{abstract}

\section{Can a correct warning lead to a costly decision?}
At step 42 of a run on business news, the optimizer predicted that loss would fall. A correction predicted a small rise. Loss rose. The correction reduced forecast error by 91.74\% and prompted a 22.12\% cut in the next learning rate. Yet the corrected model finished with higher loss on two sets of unseen articles.

\textbf{Was the cut responsible?} The two runs also took different actions at step 101. Comparing whole schedules \citep{solar} tells us which run finished ahead. It cannot tell us whether the later disagreement required another correction or followed from the first cut.

\textbf{What we add.}
We distinguish the choice of forecast from the action it triggers. At step 101, both forecasts implied the same action on the corrected run's state. Only step 42 required correction. Proposition~\ref{prop:set} tells us when one choice explains the final gap. Proposition~\ref{prop:pairedmasks} gives the minimum number of choices that must differ when we reconstruct both runs.

\clearpage

\section{How earlier work connects predictions to decisions}

\subsection{How far should an optimizer move?}
AdamW scales updates using gradient statistics and applies weight decay separately \citep{adam}. Eve adjusts the rate using objective changes \citep{eve}. Hypergradient descent estimates how a different earlier rate would have affected current loss \citep{hyper}. Feedback controllers respond to observed progress \citep{pd}.

Mechanic learns a schedule multiplier \citep{mechanic}. Prodigy estimates distance to a solution \citep{prodigy}. We ask when a forecast error justifies changing the multiplier. If loss falls less than expected, the rate, the direction or the forecast itself could be at fault.

Adafactor caps the root mean square (RMS) of an update \citep{adafactor}. StableAdamW uses a related limit to reduce loss spikes \citep{stableadamw}. Our controller remembers requests for larger steps during a temporary cap. We check when a request first affects the applied rate.

\subsection{What does a loss prediction contribute?}
K-FAC uses agreement between predicted and observed loss reduction to adjust damping \citep{kfac}. A stochastic line search tests a candidate step against a decrease condition \citep{linesearch}. AutoLRS forecasts validation loss from short trials at candidate rates \citep{autolrs}.

Our optimizer takes one step per training block, with no retry. We forecast the change in loss on a small set of examples using a gradient inner product. Similar products quantify the contributions of training examples \citep{shapley}. Here the forecast guides the next step.

\subsection{Does feedback from the current run matter?}

A learned scheduler can use training history \citep{xu}. \citet{lhopt} transferred a fixed schedule to a larger task. In language model pretraining, \citet{solar} obtained lower perplexity with live feedback than with several replayed schedules.

Our replay borrows only the multipliers from another run on the same model and task. Each run uses its own gradients. We measure both the timing of smaller steps and total movement because live feedback can change both.

\subsection{When does better prediction lead to a better decision?}

Decision-focused learning evaluates forecasts through the decisions they support \citep{spo,mandi}. A more accurate forecast can leave a choice unchanged if both predictions lie on the same side of a threshold. \citet{margin} use distance to such a threshold to select labels in contextual linear optimization. In our controller, even a threshold crossing can leave the decision unchanged if a safety check already forced a cut.

Actions shape later observations \citep{ross2011}, complicating off-policy evaluation \citep{jiang2016}. The performance difference identity expresses the final gap as a sum of effects \citep{trpo}. We check when only one term can remain (Appendix~\ref{app:switch}).

\textbf{What is minimized?} \citet{tsirtsis} search for a better outcome by changing a limited number of actions. We fix both observed outcomes and all intermediate states and actions. We minimize how often two schedules must select different forecast rules to reproduce those paths. One such choice can explain six different actions (Figure~\ref{fig:pairedmasks}).

\section{How the controller chooses the next learning rate}

\subsection{From a starting rate to an applied rate}

The optimizer first proposes a rate from the current training data. A controller then scales that proposal by a multiplier $c_t$. For example, $c_t=0.5$ halves the rate. Finally, a temporary cap may reduce the step further. We record all three quantities so that we can tell whether a decision reached the model.

Let $g_t$ and $\ell_t$ denote the gradient and loss on training block $t$. We compare them with moving averages $G$ and $L$. The first block initializes both averages. Later blocks receive weight 0.1 after the comparison. Two signals describe how closely the new gradient agrees with past gradients ($a_t$) and how far the current loss exceeds its recent average ($h_t$).
\begin{equation}
a_t=\cos(g_t,G),\qquad h_t=\frac{[\ell_t-L]_+}{\max(L,10^{-6})},\qquad [x]_+=\max(x,0).
\end{equation}
A difficult block can raise $h_t$ even if the previous step helped. To avoid responding fully to a single block, we smooth the provisional rate $r_t$ into $q_t$. The supplied starting rate is $b$.
\begin{equation}
 r_t=b\frac{1+0.4a_t}{1+h_t},\qquad q_1=r_1,\qquad q_t=0.75q_{t-1}+0.25r_t\quad(t>1).
\end{equation}
Strong disagreement ($a_t<-0.15$) halves the proposal, so $s_t=0.5$ in that case and $1$ otherwise. Let $d_t$ be the bias-corrected Adam direction including decoupled weight decay. The proposed rate is $\tilde\eta_t$, the cap contributes a factor $f_t$, and the optimizer applies $\eta_t$.
\begin{equation}
 \tilde\eta_t=q_t s_t c_t,\qquad \eta_t=f_t\tilde\eta_t,\qquad \theta_{t+1}=\theta_t-\eta_t d_t .
\end{equation}
The applied rate $\eta_t$ updates the adapters $\theta_t$. Without a limit, $f_t=1$. The main comparisons retain the AdamW direction and moments. A legacy comparator also changes direction and can reset moments.

\subsection{What does the forecast predict?}

We reserve eight fixed text blocks to measure progress. We call this set the \emph{monitor}. Before a monitored step, we estimate the change in its loss $M$ using its gradient $H$. We then take the step and measure the actual change. The raw forecast $p_t$, the observed change $y_t$ and the signed error $e_t$ are
\begin{equation}
 p_t=-\eta_t H^\top d_t,\qquad
 y_t=M(\theta_{t+1})-M(\theta_t),\qquad e_t=y_t-p_t.
\end{equation}
A negative change means loss fell. A positive error means that the forecast was too optimistic. The corrected forecast adds a weighted average of earlier signed errors to $p_t$ (Section~\ref{sec:action}). We observe the first two updates of each 20-step window, or 20 updates per 200-step run. Study I reuses the first monitor gradient for the second forecast. Studies II and III recompute it.

\subsection{A controller that can only slow down}

Within each window, the one-sided controller reduces $c_t$ when earlier predictions were too optimistic in total. Two similar shortfalls strengthen the response. The multiplier resets to one at the start of the next window. Appendix~\ref{app:a} gives the exact rule.

This design has a structural limit. Since $c_t\leq1$, $s_t\leq1$ and $q_t\leq1.4b$, the applied rate cannot exceed $1.4b$. If $b$ is one tenth of the nominal value, the controller cannot reach even one sixth of that nominal rate.

\subsection{A controller that can also speed up}

Would a slightly larger previous step have helped on the current block? With the previous direction fixed, the derivative of current loss with respect to the preceding rate is $-g_t^\top d_{t-1}$. We use the cosine between $g_t$ and $d_{t-1}$ to remove the scale dependence and set it to zero initially. A positive cosine favors a larger previous step locally. It cannot tell us the best rate for the next block.

We first check for warning signs. A separate set of eight blocks, the \emph{guard}, tracks deterioration from the initial model. A large rise in guard loss, a sudden jump in training loss or evidence of an excessive previous rate can force a cut regardless of the forecast.

If those checks pass and the raw forecast is reliable enough, the controller consults the selected forecast. A predicted loss increase above the threshold triggers a cut. A predicted decrease permits a raise only if gradients agree, guard loss has barely deteriorated and the previous monitored decision was not a cut. Otherwise the multiplier stays unchanged. Table~\ref{tab:rule} gives the thresholds in decision order.

The multiplier starts at one. After a monitored step, $c_{t+1}=\operatorname{clip}(c_t\exp(u_t),0.1,10)$, where $u_t$ is the selected log increment. Between observations it stays fixed. On the first update the gradient agrees with itself and the loss surprise is zero, giving a rate of $1.4b$ before any cap. Study II compares two variants that differ only in the forecast supplied to the last two tests.

\subsection{Why protect the first five steps?}

Feedback arrives too late to protect the first step. We therefore try two limits before the weights change. One caps the proposed rate directly. The other caps the RMS movement across $N$ trainable parameters. If $|\tilde\eta_t|\|d_t\|_2/\sqrt{N}$ exceeds the limit, we lower $f_t$ until the step fits. Two choices of multiplier can then yield the same applied rate. The controller remembers its choice and forecasts the effect of the rate actually applied.

We compare no cap, an RMS cap on step one, an RMS cap on steps one through five and a rate cap on steps one through five. Appendix~\ref{app:a} gives the calibration procedure.

\section{Which comparisons answer which questions?}

\subsection{The task and the matched runs}

We fine-tune language models to predict the next token in AG News articles \citep{news}. The labels separate world news, sports and business. They are never prediction targets. Every run takes 200 updates, each on one 64-token block with 63 prediction targets. Each step is final, with no trial updates or rollbacks.

Study I tests a controller that can only slow down. Study II allows increases and decreases. Both use Qwen2.5-0.5B \citep{qwen}. Study III examines early protection on this model and tests forecast correction on Qwen2.5-1.5B and SmolLM2-1.7B \citep{smol}. Each study uses five seeds. Within a matched set, the methods start with identical adapters and see the same blocks in order.

We train rank-four low-rank adapters (LoRA) \citep{lora} on each layer's query and value projections, with scaling $8/4$. The backbone stays frozen in BF16. Adapters, moments and cross-entropy arithmetic use FP32. Adam coefficients are $(0.9,0.999)$, the numerical stabilizer is $10^{-8}$ and weight decay is 0.01.

Studies I and II use one article per block, with fresh articles in Study II. Study III assigns fresh records to roles before packing articles from the same topic with end-of-sequence separators. Tokenizers can cover different amounts of text in 64 tokens. We therefore compare loss within each model and study.

\begin{table}[!htb]\centering
\caption{Original studies. Each method has 15 runs per model and rate. Counts exclude initial scores, development, timing and the 51 follow-up runs in Section~\ref{sec:gpu}.}\label{tab:runs}\par\medskip
\arr{1.12}
\begin{tabular*}{\linewidth}{@{\extracolsep{\fill}}llrrrr@{}}
\toprule
Study & Base-rate multiples & Methods & Runs & Updates & Checkpoints\\
\midrule
I, main & $0.5,1,2$ & 8 & 360 & 72,000 & 1,800\\
II, main & $0.5,1,2$ & 8 & 360 & 72,000 & 2,520\\
II, stress & $0.1,10$ & 4 & 120 & 24,000 & 840\\
III, protection & $10$ & 4 & 60 & 12,000 & 660\\
III, two larger models & $0.5,1,2$ & 5 & 450 & 90,000 & 4,950\\
\midrule
Total & & & 1,350 & 270,000 & 10,770\\
\bottomrule
\etab
\end{table}

\subsection{How we isolate forecast correction}
\textbf{What changes within a pair?} We compare 135 pairs drawn from the 1,350 runs in Table~\ref{tab:runs}. Each model contributes three topics, five seeds and three starting rates. Both controllers track the same kinds of errors and apply the same reliability test. The raw controller uses the original forecast. The corrected controller adds an exponential moving average of past signed errors. Tables in Studies II and III call it \emph{live}.

\textbf{How do we isolate one choice?} We hold the recorded state fixed and try both forecasts in the decision rule. If they imply different actions, we call that step a \emph{switch}. We count switches along the corrected run, then compare the two runs' final losses. Section~\ref{sec:proof} shows why one switch suffices to isolate one choice even when the runs later take different actions.

\textbf{Live versus fixed or replayed.}
Fixed control uses a constant chosen on development runs. Replay uses another run's multipliers in order. All three methods compute their own $q_t$, $s_t$ and direction. Only the source of $c_t$ changes.

\textbf{Larger models.} In Study III we added one raw counterpart for each of the 90 live runs. Each pair shares a monitor, reliability check, guard and five-step RMS cap. We count each live run once.

\textbf{Starting rates.} We use half, once or twice a development-selected reference rate, which we call the nominal rate. These multiples refer to the supplied base $b$. The optimizer may apply a different rate even at step one. Study II also tests $0.1\times$ and $10\times$.

In Studies I and II, development on separate documents selected the smallest of three AdamW rates, $b_\star=0.000675$. We also tested $0.00135$ and $0.0027$. Scheduled AdamW uses five linear warm-up steps and a cosine tail ending at 10\%. The hypergradient comparator uses a nonnegative additive rate update with gain $10^{-8}$. Both choices came from three-candidate grids. The hypergradient method changed its rate very little. These small searches leave room for stronger baselines.

\subsection{How we judge success}

We measure final performance on two sets of unseen text from the training topic. The primary set contains 40 blocks and the secondary set 32. We call these sets \emph{panels}. Lower mean negative log-likelihood (NLL), measured in nats per target token, is better. A gain on both panels means that the corrected run achieved strictly lower loss on each.

We also check whether performance on Science/Technology text deteriorated. At each checkpoint we test two reference sets of 40 and 32 blocks separately. A check fails if perplexity exceeds its initial value by more than 1\%. The controller never sees any of the four evaluation sets.

All studies score steps 10, 20, 50, 100 and 200. Study II adds steps 1 and 5. Study III records every step through step 6 as well as the five common checkpoints. We retain the initial measurement. No run stopped early.

\textbf{Planned comparisons.} Studies I and II specified tests by rate (Appendix~\ref{app:b}). Study III specified the early protection outcomes. We fixed the pairings, first-disagreement predictions and seed-level analysis locally before training the 90 raw counterparts. We already knew the corrected outcomes. This was a matched follow-up on existing tasks and seeds.

\textbf{Exploratory comparisons.}
We used existing logs to study alternative forecasts, decision rules, error shares and caps. We grouped pairs by starting rate, forecast accuracy and gain size after seeing the results. The individual decision analyses reuse these runs.

\section{Does the starting rate still matter?}

\subsection{Slowing down helps at a high starting rate}

We first compare complete controllers. Section~\ref{sec:action} then isolates the contribution of the forecast itself.

In Study I the answer depends on where training begins (Table~\ref{tab:one}). At twice the nominal rate, allowing the controller to slow down reduced final primary loss in 14 of 15 pairs compared with disabling that option. The mean gain of 0.01417 nats per token met the prespecified quality criterion. At half the nominal rate, slowing down raised mean loss by 0.00255. The controller had no way to speed up an already slow start.

\begin{table}[!htb]\centering
\caption{Study I. Final NLL by starting rate and evaluation panel. Each rate column reports the primary panel. The last two columns weight each of the 45 runs per method equally. Values are rounded after averaging.}\label{tab:one}\par\medskip

\arr{1.10}
\begin{tabular*}{\linewidth}{@{\extracolsep{\fill}}lrrrrr@{}}
\toprule
Method & $0.5\times$ & $1\times$ & $2\times$ & Primary mean & Secondary mean\\
\midrule
AdamW&2.97894&2.97936&3.03819&2.99883&2.86789\\
Scheduled AdamW&3.00046&2.97906&2.97546&2.98500&2.85467\\
Legacy controller&2.98306&2.97683&3.01975&2.99322&2.86138\\
Live attenuation&2.98190&2.97598&3.00981&2.98923&2.85879\\
No attenuation&2.97935&2.97750&3.02398&2.99361&2.86579\\
Fixed reduction&2.98124&2.97699&3.01257&2.99026&2.86007\\
Replay&2.98111&2.98021&3.01166&2.99099&2.86036\\
Hypergradient&2.97857&2.97966&3.04015&2.99946&2.86841\\
\bottomrule
\etab

\end{table}

\begin{figure}[!htb]\centering
\includegraphics[width=.94\linewidth]{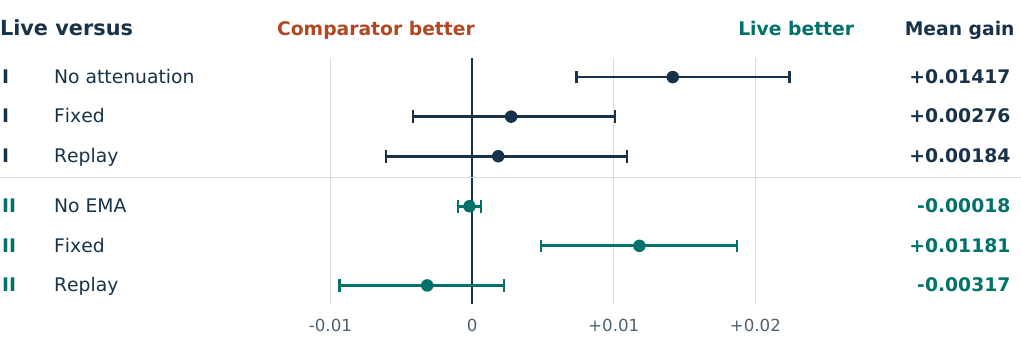}
\caption{Rows I and II refer to the two studies. At twice the nominal rate, replacing live feedback with replay gives small differences in opposite directions in the two studies. Dots show comparator NLL minus live NLL. Lines are paired 95\% bootstrap intervals over 15 pairs. Positive gains favor live control.}\label{fig:contrasts}
\end{figure}

Did the controller slow down at particularly helpful moments? At $2\times$, live control beat replay in eight pairs and lost in seven. Its mean advantage was 0.00184 and became $-0.00113$ without the largest win. Live control also moved the parameters less in total (summed update norms of 33.40 versus 34.12). We cannot separate the effect of timing from the amount of movement (Figure~\ref{fig:contrasts}).

\subsection{Allowing both raises and cuts narrows the range of final losses}

Study II tests both controllers on the same fresh articles. We measure sensitivity to the starting rate by subtracting the best mean loss from the worst across the three rates (Table~\ref{tab:two}). A smaller range means the choice of starting rate mattered less. A method could have a narrow range and still perform poorly at every rate.

\begin{table}[!htb]\centering
\caption{Study II. Final NLL on fresh AG News examples. Fixed and replay use the same underlying adaptive proposal as live. Independent development runs supply the multipliers for fixed and replay. Raw is bidirectional control without the additive forecast correction.}\label{tab:two}\par\medskip

\arr{1.10}
\begin{tabular*}{\linewidth}{@{\extracolsep{\fill}}lrrrrr@{}}
\toprule
Method & $0.5\times$ & $1\times$ & $2\times$ & Primary mean & Secondary mean\\
\midrule
AdamW&2.94927&2.94713&3.01065&2.96902&2.92194\\
Scheduled AdamW&2.97017&2.94635&2.94364&2.95338&2.91267\\
Hypergradient&2.94858&2.94680&3.01232&2.96923&2.92387\\
One-sided (Study I)&2.95298&2.94509&2.98180&2.95995&2.91671\\
Bidirectional, raw&2.94664&2.94326&2.94674&2.94555&2.90255\\
Bidirectional, live&2.94614&2.94047&2.94692&2.94451&2.90170\\
Fixed multiplier&2.94503&2.94460&2.95873&2.94946&2.90696\\
Replay&2.94224&2.94129&2.94375&2.94243&2.90010\\
\bottomrule
\etab

\end{table}

The range fell from 0.06353 with AdamW to 0.00645 with live control, a reduction of 89.8\%. At half the nominal rate the controller raised the multiplier to 1.466 on average. At the nominal and doubled rates it used averages of 0.900 and 0.623.

A user experiences one run at a time. We therefore also held initialization and text fixed, measured the range for each seed and topic, then averaged those 15 ranges. In this exploratory check, the range narrowed in every set. The average fell from 0.06546 to 0.01373, a 79.0\% reduction. The larger figure above averages losses first, which can hide variation within individual sets.

\subsection{What does live feedback add?}

At twice the nominal rate, live bidirectional control beat the one-sided rule in all 15 pairs. The mean gain was 0.03488 (paired 95\% interval $[0.0255,0.0440]$). Several features changed together, including the monitor and the decision rule. Scheduled AdamW did slightly better on average than live control. The mean difference, scheduled minus live, was $-0.00328$ with interval $[-0.0077,0.0005]$.

At that same rate, live beat a fixed multiplier in 13 pairs. The advantage of 0.01181 fell below the prespecified 0.01362 margin, and the Holm-adjusted sign-test $p$ was 0.118. Live lost to replay in ten pairs. Across all three rates it won 23 of 45 comparisons with replay, yet replay had the lower mean on both panels. A few larger differences can outweigh a small majority of wins.

Mean cumulative applied rates were 0.12428 for live, 0.12886 for fixed and 0.12916 for replay. Differences in total movement persist. We cannot conclude that the methods are equivalent or that replay is intrinsically superior. Appendix~\ref{app:b} gives the paired contrasts.

\textbf{Was error correction necessary for a narrow range?} The controller using raw forecasts already had a range of 0.00348 across the three means. Its mean within-set range was 0.01384, close to the corrected controller's 0.01373. Most of the observed stability was present before we added the correction.

\subsection{Does the pattern hold on larger models?}

On both larger models, the controllers with monitoring had a narrower average within-set range than the protected proposal alone (Table~\ref{tab:large}). The difference between raw and corrected forecasts was smaller. To see what the correction contributed, we now compare these two controllers one decision at a time.

\begin{table}[!htb]\centering
\caption{Study III. Mean final NLL over 45 runs and mean range over 15 matched sets per model. Protected uses the adaptive proposal and a five-step RMS cap. Both monitored controllers use this cap. Lower is better.}\label{tab:large}\par\medskip
\arr{1.1}
\begin{tabular*}{\linewidth}{@{\extracolsep{\fill}}lrrrr@{}}
\toprule
&\multicolumn{2}{c}{Qwen2.5-1.5B}&\multicolumn{2}{c}{SmolLM2-1.7B}\\
\cmidrule(lr){2-3}\cmidrule(lr){4-5}
Method & NLL & Range & NLL & Range\\\midrule
AdamW &3.02531&0.04558&2.85831&0.13864\\
Scheduled AdamW &3.02589&0.05358&2.82435&0.04390\\
Protected &3.02338&0.03825&2.83728&0.07730\\
Raw &3.00807&0.01727&2.81861&0.03516\\
Live (EMA) &3.00770&0.01649&2.81429&0.02633\\\bottomrule
\etab
\end{table}

\newpage
\section{When does a better prediction change training?}\label{sec:action}

\subsection{Which forecast was closer?}

We compare two forecasts for the same update. The raw forecast uses the current slope of the monitor loss. The corrected forecast adds a running estimate $m$ of how much the raw forecast has missed by, including the sign. If loss repeatedly falls less than predicted, $m$ is positive and the corrected forecast predicts a smaller drop. We compute the forecast before observing $y_t$ and update $m$ afterward.
\begin{equation}
 \widehat y_t=p_t+\lambda_t m_{\rm previous},\qquad
 m_{\rm new}=0.5m_{\rm previous}+0.5(y_t-p_t).
\end{equation}
The first monitored update uses zero adjustment. Its error initializes $m$. The second expression then applies after each later measurement. The factor $\lambda_t$ reduces the adjustment for very small steps (Appendix~\ref{app:a}). The history stays fixed between measurements.

Each corrected run gives us 20 opportunities to compare both forecasts with the same observed change. We include the first observation, when the forecasts agree. We average the absolute errors within each run, then across 45 runs per model. The number of runs that improved and the change in mean error can point in different directions (Table~\ref{tab:errors}).

\begin{table}[!htb]\centering
\caption{Forecast accuracy on the recorded live paths. Errors are mean absolute errors in millionths of a nat per token. Reduction compares the two means within a row. The last column counts runs with lower mean error after correction.}\label{tab:errors}\par\medskip
\arr{1.14}
\begin{tabular*}{\linewidth}{@{\extracolsep{\fill}}llrrrr@{}}
\toprule
Study & Model & Raw & Corrected & Reduction & Improved runs\\\midrule
II & Qwen2.5-0.5B &267.27&204.30& $+23.56\%$ &40/45\\
III & Qwen2.5-1.5B &1,558.15&2,362.69& $-51.63\%$ &33/45\\
III & SmolLM2-1.7B &1,750.15&2,024.90& $-15.70\%$ &12/45\\\bottomrule
\etab
\end{table}

On Qwen2.5-0.5B, correction reduced mean absolute error by 23.56\%. On Qwen2.5-1.5B, it helped in 33 runs but increased the mean error by 51.63\%. One Sports run at $2\times$ accounts for the reversal. Omitting it would give an 8.78\% reduction. We keep it in all main results. On SmolLM2, mean error rose at every starting rate (Appendix~\ref{app:rates}). The studies also differ in text packing and early protection, so we cannot attribute these differences to model size alone.

\subsection{Would the controller choose a different multiplier?}

Imagine revising an expected large drop in loss to a smaller drop. Both forecasts still point in the same direction. To see whether that revision matters, we substitute the raw forecast at each recorded decision on the corrected run. We leave all other inputs fixed and check three conditions.

\textbf{Did the prediction change category?} We label forecasts below $-\tau$ as decreases and above $+\tau$ as increases, where $\tau=0.00001$. The rest are neutral. A change of category counts as one \emph{crossing}, even when the forecast moves all the way from decrease to increase.

\textbf{Could the controller use the forecast?} A crossing is \emph{eligible} if the raw signal passes the reliability test and no earlier safety check has already forced a cut. Neither check uses hindsight about which forecast proved more accurate.

\textbf{Did the choice survive the remaining checks?} A raise needs extra evidence. The multiplier also has upper and lower limits, so distinct choices can end at the same value. We compare the two next multipliers after applying these limits (Appendix~\ref{app:bound}).

\begin{table}[!htb]\centering
\caption{From a forecast correction to a different multiplier. Read the counts from left to right. The two percentages divide changes by all observations and by eligible crossings, respectively. All comparisons use recorded states.}\label{tab:boundary}\par\medskip
\arr{1.16}
\begin{tabular*}{\linewidth}{@{\extracolsep{\fill}}lrrrrrr@{}}
\toprule
Model & Observations & Crossings & Eligible & Changes & Of all & Of eligible\\\midrule
Qwen2.5-0.5B &900&50&25&22&2.44\%&88.00\%\\
Qwen2.5-1.5B &900&72&33&28&3.11\%&84.85\%\\
SmolLM2-1.7B &900&119&42&41&4.56\%&97.62\%\\\bottomrule
\etab
\end{table}

\begin{figure}[!htb]\centering
\includegraphics[width=\linewidth]{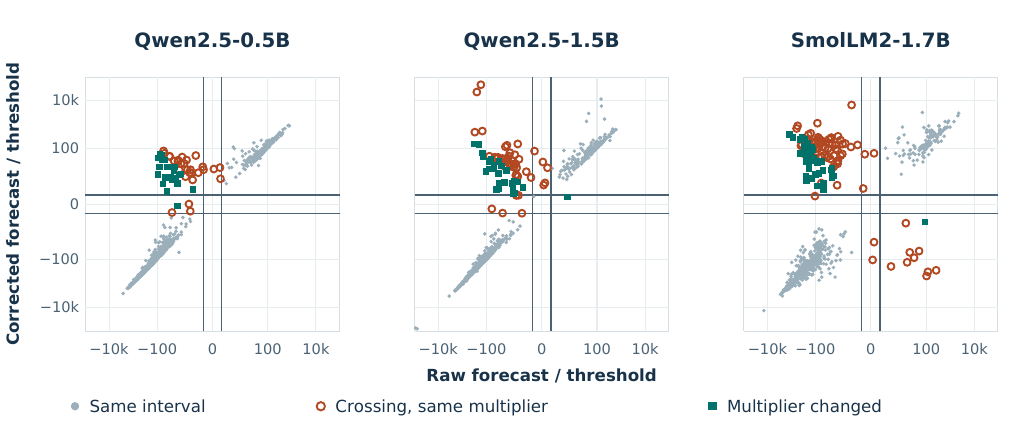}
\caption{Each point is one monitored update. Both axes mark the thresholds $-0.00001$ and $+0.00001$. Tick labels are in units of $\tau=0.00001$, with spacing given by $\operatorname{asinh}(p/\tau)$. Teal squares indicate different next multipliers. Most lie above and to the left of the center, where the correction turns an expected decrease into an expected increase. Points overlap.}\label{fig:boundary}
\end{figure}

\subsection{Why do the same 69 decisions appear as 3.83\% and 92\%?}

On the two larger models, switching forecasts changed the next multiplier at only 69 of 1,800 monitored steps (3.83\%). Table~\ref{tab:boundary} explains why. The forecasts agreed on the category at 1,609 steps. Of the 191 crossings, 111 failed the reliability test and five more met a higher-priority rule. That left 75 eligible crossings. Within this smaller group, the same 69 changes represent 92\%. The direction of the crossing explains this high fraction.

\begin{table}[!htb]\centering
\caption{Forecast transitions on the two larger models. The first two columns describe the predicted change in \emph{loss} for the same update. Smaller and larger compare the \emph{next multiplier} under the corrected forecast with the one under the raw forecast. Counts include only the three main rates.}\label{tab:directions}\par\medskip
\arr{1.14}
\begin{tabular*}{\linewidth}{@{\extracolsep{\fill}}llrrrrr@{}}
\toprule
Raw & Corrected & Crossings & Eligible & Changed & Smaller & Larger\\\midrule
Decrease & Increase & 164 & 67 & 67 & 67 & 0\\
Decrease & Neutral & 6 & 6 & 0 & 0 & 0\\
Increase & Decrease & 10 & 1 & 1 & 0 & 1\\
Increase & Neutral & 1 & 1 & 1 & 0 & 1\\
Neutral & Decrease & 2 & 0 & 0 & 0 & 0\\
Neutral & Increase & 8 & 0 & 0 & 0 & 0\\
\midrule Total & & 191 & 75 & 69 & 67 & 2\\
\bottomrule
\etab
\end{table}

\textbf{A predicted drop became a rise.} This happened in 164 of 191 crossings and 67 of 75 eligible cases (Figure~\ref{fig:boundary} and Table~\ref{tab:directions}). All 67 eligible cases triggered a cut. The raw forecast would have held the multiplier steady in 65 and raised it in two.

\textbf{The other eight eligible crossings.} Six changed from a drop to neutral. Both forecasts led to a hold because the tests for a raise had already failed. The remaining two changed from a rise to neutral or a drop. Both canceled a cut.

For example, with a current multiplier of 1, a cut would give $\exp(-0.25)\approx0.779$. Canceling the cut leaves the multiplier at 1. This distinction matters because neither of the two larger choices represented an increase above the current multiplier.

\subsection{Which part of the rule uses the correction?}

Two comparisons help explain this pattern. First, keep the rule and change the forecast. Second, keep the corrected forecast and change the rule. We repeat each choice at the recorded state with the same earlier safety checks. We never carry the alternative choice into a later step (Table~\ref{tab:rule_short}).

\begin{table}[!htb]\centering
\caption{Four rules at the same recorded steps on the two larger models. The first comparison counts eligible crossings where raw and corrected forecasts select different multipliers. The second holds the corrected forecast fixed and counts differences from the original rule across all 1,800 decisions. A run counts once if any decision differs.}\label{tab:rule_short}\par\medskip
\arr{1.10}
\begin{tabular*}{\linewidth}{@{\extracolsep{\fill}}lrrrr@{}}
\toprule
&\multicolumn{2}{c}{Change the forecast}&\multicolumn{2}{c}{Change the rule}\\
\cmidrule(lr){2-3}\cmidrule(lr){4-5}
Rule & Disagreements & Rate & Decisions & Runs\\\midrule
Original & 69/75 & 92\% & 0 & 0/90\\
Raises disabled & 69/75 & 92\% & 246 & 88/90\\
Forecast cuts disabled & 2/75 & 2.67\% & 316 & 89/90\\
Raise checks removed & 75/75 & 100\% & 860 & 90/90\\
\bottomrule
\etab
\end{table}

Disabling raises preserved the same 69 disagreements. Disabling forecast-triggered cuts left only two, both cases where correction prevented a raise. Removing the extra checks for raises made all 75 crossings change the choice. Appendix~\ref{app:rules} traces these changes by model and direction.

\subsection{How often did a more accurate forecast change the decision?}

On the larger models, correction brought 882 forecasts closer to the observed loss change. In 856 of those cases the next multiplier stayed the same. Only 26 of the 69 changes followed an improvement in accuracy. These are counts of individual monitored steps, so one run can contribute several changes.

On Qwen2.5-0.5B, 21 of 25 eligible crossings reversed a predicted decrease into an increase. All 21 triggered cuts. One further correction canceled a proposed increase, giving 22 smaller multipliers in total. Of 531 more accurate forecasts, 516 left the multiplier unchanged. We next check the predictions against complete runs, starting with this smaller model.

\subsection{What if every decision in a run stays the same?}\label{sec:pairs}

We now count pairs of complete runs. For each pair we start the raw and corrected controllers with the same weights and text. While the multipliers agree, the two runs should share a model state. This gives us a direct check on the first disagreement predicted from the log.

On Qwen2.5-0.5B, the 22 individual changes occurred in 17 pairs. The log identified the first disagreement in all 17, between steps 21 and 161. In the remaining 28 pairs all 200 multipliers and all saved adapter checkpoint hashes matched.

\begin{table}[!htb]\centering
\caption{Two views of the same 45 Qwen2.5-0.5B pairs. Panel A compares held-out final loss with the raw controller. Panel B scores both forecasts on the corrected controller's path. The \emph{Improved} column counts runs with lower mean absolute error. The \emph{Share} column measures each group's contribution to the net error reduction.}\label{tab:split}\par\medskip

\arr{1.07}
\begin{tabular*}{\linewidth}{@{\extracolsep{\fill}}lrrrr@{}}
\toprule
\multicolumn{5}{@{}l}{\textbf{A. Final loss by forecast accuracy at the first disagreement}}\\
Absolute forecast error & Lower loss & Same loss & Higher loss & \textbf{Total pairs}\\
\midrule
Smaller & 9 & 0 & 3 & \textbf{12}\\
Larger or equal & 1 & 0 & 4 & \textbf{5}\\
No disagreement & 0 & 28 & 0 & \textbf{28}\\
\midrule
\textbf{Total} & \textbf{10} & \textbf{28} & \textbf{7} & \textbf{45}\\
\bottomrule
\etab
\smallskip
\arr{1.07}
\begin{tabular*}{\linewidth}{@{\extracolsep{\fill}}lrrrr@{}}
\toprule
\multicolumn{5}{@{}l}{\textbf{B. Forecast accuracy by agreement over the full run}}\\
Multiplier sequences & Pairs & Improved & Error reduction & Share of net reduction\\
\midrule
Same & 28 & 26 & 29.01\% & 70.69\%\\
Different & 17 & 14 & 16.21\% & 29.31\%\\
\midrule
All & 45 & 40 & 23.56\% & 100.00\%\\
\bottomrule
\etab
\end{table}

\textbf{What does 70.69\% measure?} In 26 of the 28 pairs with identical decisions, forecasts improved. To measure how much these pairs contributed, we added up the reductions in absolute error, subtracting any increases. All 28 pairs together supplied 70.69\% of the total net reduction across 45 pairs (Table~\ref{tab:split}B). This percentage measures forecast error saved. It says nothing about the size of a gain in final loss. We formed these groups after training (Appendix~\ref{app:c}).

\textbf{What happened in the other 17 pairs?} At the first disagreement, correction improved the forecast in 12 pairs. Nine of those finished with lower primary loss and three with higher loss. Of the five with a worse forecast, one finished ahead. Section~\ref{sec:switch} checks when one forecast change suffices to account for the full sequence.

Across all 45 pairs, correction lowered mean final loss by 0.00104 nats per token. The paired interval included zero at each main rate. Removing the largest gain reduced the mean benefit to 0.00021. Omitting that seed across all topics and rates reduced it to 0.00008. We retained all pairs in the main analysis.

\subsection{Can a training log locate the first different decision?}\label{sec:follow}

We repeated the check on the two larger models. Before training each raw counterpart, we used its corrected partner's log to predict the first decision at which a raw forecast would change the multiplier, if any.

The logs identified that step exactly in 20 Qwen and 22 SmolLM2 pairs. All 42 applied a different rate on the next update. In the other 48 pairs, decisions, saved adapter hashes and final losses agreed throughout. Of the 69 local differences, 42 were therefore first disagreements on a shared history. The remaining 27 occurred after the runs had separated.

\begin{figure}[!htb]\centering
\includegraphics[width=0.99\linewidth]{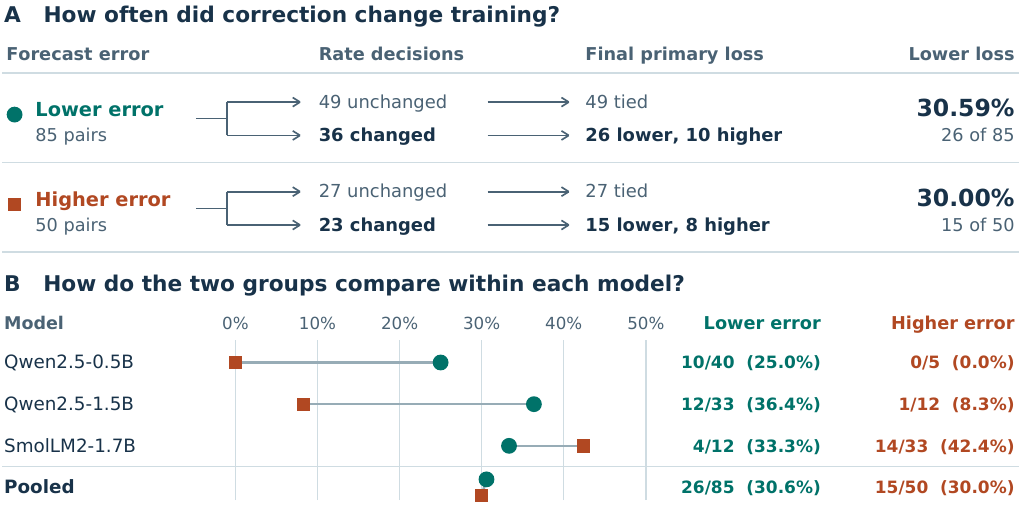}
\caption{From forecast to decision to outcome. A groups pairs by whether correction lowered or raised mean absolute forecast error. A changed decision means the controllers chose different multipliers at least once. All 76 pairs with identical choices tied on final primary loss. B shows the fraction with strictly lower loss under correction, including ties in each denominator. Circles mark lower forecast error and squares mark higher error.}\label{fig:outcomes}
\end{figure}

\textbf{Across all three models.} Of 85 pairs with lower forecast error, 49 made identical decisions (Figure~\ref{fig:outcomes}). This counts pairs. Table~\ref{tab:split}B measures their share of the total error reduction.

\subsection{Did training finish with lower loss?}\label{sec:ratepairs}

On each larger model, we averaged the change in primary loss within each seed. Both adjusted intervals based on the five seed means include zero (Table~\ref{tab:rawmain}A). Benefit and harm remain plausible.

We also counted pairs with lower loss on \emph{both} panels by starting rate. This exploratory comparison includes all 30 pairs per rate, even those with identical decisions.

\begin{table}[!htb]\centering
\caption{Paired results at step 200. A reports the planned comparison on the primary panel. Gain is raw minus corrected NLL in nats per target token. Intervals use five seed means and adjust for two models. W/T/L counts lower, equal and higher loss with correction. B is exploratory. The error columns refer to the first different decision.}\label{tab:rawmain}\par\medskip
\arr{1.10}
\begin{tabular*}{\linewidth}{@{\extracolsep{\fill}}lrrrrr@{}}
\toprule
\multicolumn{6}{@{}l}{\textbf{A. Mean loss by model on the primary panel}}\\
Model & Raw & Corrected & Gain & 97.5\% interval & W/T/L\\\midrule
Qwen2.5-1.5B & 3.008072 & 3.007705 & $+0.000368$ & $[-0.001687,+0.002422]$ & 13/25/7\\
SmolLM2-1.7B & 2.818605 & 2.814287 & $+0.004318$ & $[-0.001396,+0.010032]$ & 18/23/4\\
\bottomrule
\etab
\smallskip
\arr{1.10}
\begin{tabular*}{\linewidth}{@{\extracolsep{\fill}}lrrrrr@{}}
\toprule
\multicolumn{6}{@{}l}{\textbf{B. How often did correction lower loss on both panels?}}\\
& &\multicolumn{4}{c}{Pairs with lower loss on both panels / pairs in group}\\
\cmidrule(lr){3-6}
Start & Diverged / all & Smaller error & Larger error & All divergent & All pairs\\\midrule
$0.5\times$ & 10/30 & 3/6 & 3/4 & 6/10 & 6/30\\
$1\times$ & 12/30 & 1/3 & 1/9 & 2/12 & 2/30\\
$2\times$ & 20/30 & 4/6 & 12/14 & 16/20 & 16/30\\
\bottomrule
\etab
\end{table}

\textbf{Starting rate.} Both panels favored correction in 6 of 30 pairs at half the nominal rate, 2 of 30 at the nominal rate and 16 of 30 at twice that rate. Doubling the rate increased both the number of divergent pairs (12 to 20) and the share of those pairs that improved on both panels (2/12 to 16/20). The groups overlap only partly (Appendix~\ref{app:panels}).

\textbf{Forecast accuracy.} At twice the nominal rate, the forecast worsened at the first disagreement in 14 of 20 divergent pairs. Both panels favored correction in 12 of these 14 pairs and in 4 of the 6 with a better forecast (Table~\ref{tab:panels}). These small groups were defined retrospectively.

\begin{figure}[!htb]\centering
\includegraphics[width=0.94\linewidth]{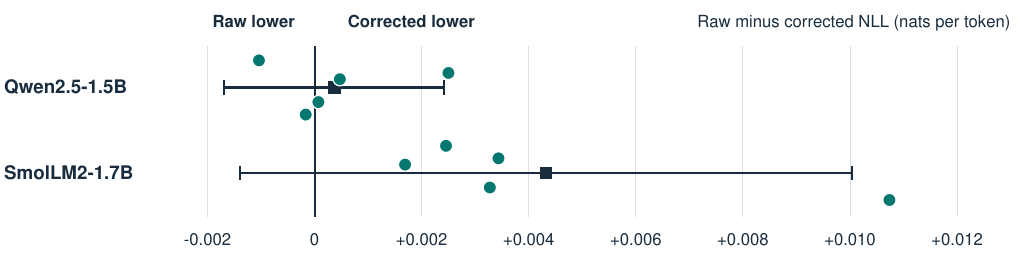}
\caption{Dots show seed means over nine topic and rate combinations. Squares show model means. Both adjusted intervals cross zero.}\label{fig:paired}
\end{figure}

Across 90 pairs, primary loss fell in 31, tied in 48 and rose in 11. The median difference was zero for each model. Three of five Qwen seed means and all five SmolLM2 seed means favored correction (Figure~\ref{fig:paired}).

\clearpage
\subsection{Did better forecasts identify the runs that benefited?}\label{sec:outcomes}
\textbf{Two ways to score a forecast.} Here we ask whether a lower \emph{average} forecast error identifies runs that benefit from correction. Section~\ref{sec:switch} asks whether the forecast was closer \emph{at the decision} that changed training. A correction can improve the average by being more accurate on many steps where the controller would take the same action either way.

For each of the 135 pairs, we score both forecasts on the same 20 monitored updates of the corrected run. We group pairs by which forecast had lower mean absolute error. Within each group, we count how often the corrected run finished with strictly lower primary validation loss. Ties stay in the denominator. This grouping is exploratory.

\textbf{Across pairs.} With better forecasts, 36 of 85 pairs changed a decision and 26 finished with lower loss. With worse forecasts, 23 of 50 changed a decision and 15 finished with lower loss. That gives \textbf{30.59\% versus 30.00\%}, a gap of 0.59 percentage points. The fractions count how often correction helped. They give a small gain the same weight as a large one.

\textbf{Within models.} On both Qwen models, correction lowered final loss more often when forecasts improved. On SmolLM2 the pattern reversed. Qwen supplied 73 of the 85 pairs with better forecasts, while SmolLM2 supplied 33 of the 50 with worse forecasts. Giving each model equal weight within each group yields 31.57\% versus 16.92\%. The smallest group has only five pairs.

\textbf{Which steps count?} Once the controllers choose differently, later forecasts can reflect the consequences of earlier choices. Scoring only the history shared by both runs changes five classifications and gives 33.33\% versus 24.44\% (Appendix~\ref{app:outcomes}). The pooled near-tie therefore establishes neither equivalence nor a causal effect of forecast accuracy.

\clearpage
\subsection{Can one better forecast make training worse?}\label{sec:switch}

Return to the Business example on Qwen2.5-0.5B (seed 30045, nominal rate). In millionths of a nat per token, the raw forecast was $-468.00$, the corrected forecast was $+62.90$ and the observed change was $+22.41$. The controller held its multiplier for the raw forecast and cut it for the corrected one. Even the exact value exceeded the cut threshold of $+10$.

\begin{figure}[!htb]\centering
\includegraphics[width=.97\linewidth]{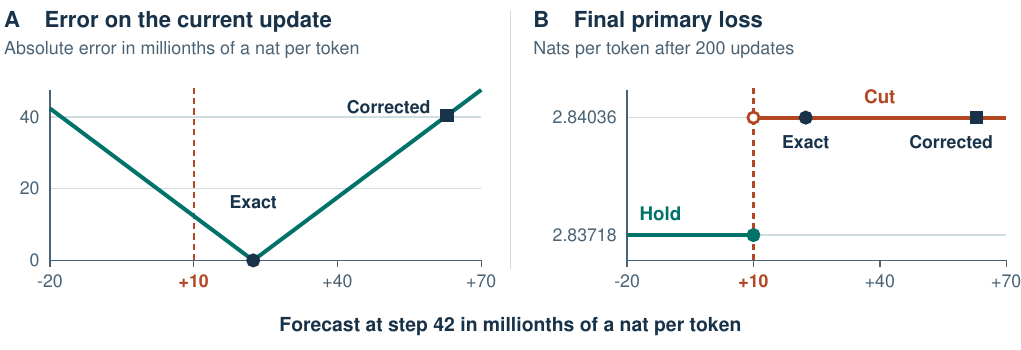}
\caption{One decision at step 42. A shows the error near the cut threshold (dashed). The raw forecast lies to the left of the plotted range. B shows the two observed final losses under the continuation described below. At the threshold the controller holds (filled circle). Just above it the controller cuts (open circle marks the excluded endpoint). The square marks the corrected forecast and the dark circle marks the exact value. We did not train at intermediate forecasts.}\label{fig:threshold}
\end{figure}

\textbf{When the ranking reverses.} Fix the state, future data and randomness. Assume the controller reaches the forecast test and cannot raise the rate. It holds for $z\leq\tau$ and cuts for $z>\tau$. Let $J_H$ and $J_C$ denote final primary loss after each choice, using the raw rule thereafter on each path's own states. For a raw forecast $p$ and a revision $q$ with $p\leq\tau<q$, the revision is closer to the observed change $y$ and leaves higher final loss exactly when
\[
             y>(p+q)/2 \qquad\text{and}\qquad J_C>J_H .
\]
Indeed, $(q-y)^2-(p-y)^2=(q-p)(p+q-2y)$. The first factor is positive. The rule changes final loss by $J_C-J_H$. The observed change lets us check the first inequality. The two continuations determine the second.

\textbf{How can two runs isolate one decision?} At every monitored state on the corrected path, substitute the raw forecast, holding all other inputs fixed. Mark a \emph{switch} if this changes the log increment $u_t$. If there is only one switch, a controller using the correction just there makes every recorded choice on that path. Given deterministic transitions and no other route from the selected forecast to future state, it therefore reaches the same final model (Proposition~\ref{prop:set}).

\begin{figure}[!htb]\centering
\includegraphics[width=.98\linewidth]{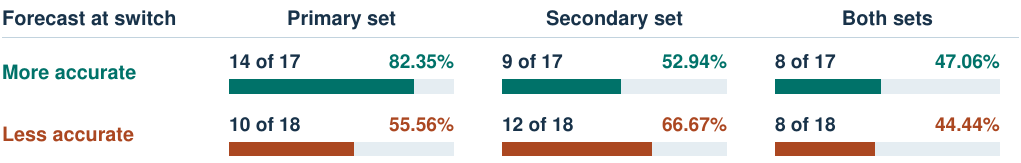}
\caption{Final loss after 200 updates in the 35 pairs with one switch. Bars show the percentage of pairs where correction lowered loss relative to raw feedback. The same pairs appear in all three columns. The last column requires lower loss on each set separately. The groups were defined after training.}\label{fig:single}
\end{figure}

\textbf{Does the answer depend on the validation set?} In 35 of the 59 divergent pairs, one switch sufficed. We grouped these pairs by whether correction reduced absolute forecast error at that switch. On the primary panel, final loss fell more often when accuracy improved (14 of 17) than when it worsened (10 of 18). The ordering reversed on the secondary panel (9 of 17 versus 12 of 18). Both panels favored correction in 8 of 17 and 8 of 18 pairs, respectively (Figure~\ref{fig:single}).

All three cases where accuracy improved but primary loss rose occurred on Qwen2.5-0.5B. Two also worsened on the secondary panel. In all three, even the exact loss change would have triggered a cut (Table~\ref{tab:reversals}). In the opening example, the cut at step 42 multiplied the next rate by $e^{-0.25}$. Both rules agreed at step 101 on the corrected path. Primary loss rose from 2.837184 to 2.840355.

\clearpage

\subsection{Which corrections are necessary?}\label{sec:proof}

A controller can change its forecast without changing training. Two tests separate these cases. The first checks the action at a fixed state. The second asks whether the \emph{whole} corrected run would be reproduced if we used the correction only at selected times.

\begin{proposition}[A bound on changes in decisions]\label{prop:bound}
At recorded state $x_i$, let $G_i=1$ if the controller reaches a forecast-dependent branch and zero otherwise. Suppose the forecast enters the rule only through its interval label $b$ (decrease, neutral or increase). For the next multiplier $c_i^+$,
\[
 \sum_i {\bf 1}\{c_i^+(p_i)\ne c_i^+(\widehat y_i)\}
 \leq \sum_i G_i\,{\bf 1}\{b(p_i)\ne b(\widehat y_i)\}.
\]
\end{proposition}
\begin{proof}
A closed gate or an unchanged label gives the same multiplier. This proves the inequality term by term. Extra conditions on raises or clipping may reduce the count further.
\end{proof}

Index the monitored decisions by $i=1,\ldots,n$. The state $x_i$ includes the model, optimizer, error averages, guard, multiplier and previous increment. Fix the initial state, data order and random inputs. Assume that $(x_i,u_i)$ determines the next state, including all intervening updates, and that the selected forecast affects training only through the increment $u_i$. Both variants update their history from the raw residual.

Let $R_i(x)$ and $C_i(x)$ denote the raw and corrected increments. On the fully corrected path $x_i^C$, form
\[
             S=\{i:R_i(x_i^C)\ne C_i(x_i^C)\}.
\]
We compare increments before clipping. Equal clipped multipliers can hide different increments that affect eligibility for a later raise.

\begin{proposition}[Minimum set of corrections]\label{prop:set}
A policy using the corrected forecast at indices in $A$ and the raw forecast elsewhere reproduces the full corrected state and action sequence if and only if $S\subseteq A$. Thus $S$ is the unique smallest such set.
\end{proposition}
\begin{proof}
Both paths start at the same state. At a shared state indexed by $i\in A$ the policy selects the corrected action. At $i\notin A$, inclusion implies $i\notin S$, so the raw action agrees. In either case the next states agree. Induction proves sufficiency. Conversely, if the policy reproduced the whole sequence while omitting some $i\in S$, it would take a different action at the same state, a contradiction.
\end{proof}

\textbf{Why the state matters.} For $S=\{k\}$, the paths match until the decision at $k$. In 21 of the 35 such pairs the observed actions differed at multiple steps. Counting those differences would overstate how many corrections were needed. The minimum applies to exact reproduction. Another path could reach equal or lower final loss.

\clearpage
\subsection{When did a less accurate forecast lead to a useful cut?}\label{sec:cutrates}

In all 18 pairs where the correction increased absolute error at the sole switch, the corrected rule cut the learning-rate multiplier ($u=-0.25$). The raw rule would have held it steady in 17 cases and raised it in one. Substituting the observed loss change would have restored the raw action in all 18 (Appendix~\ref{app:switch}).

\textbf{Where did the cuts help?} At twice the nominal rate, 6 of 8 corrected runs finished with lower loss on both panels. At the two lower rates combined, 2 of 10 did. This comparison includes all three models and only pairs with a single switch. Table~\ref{tab:rawmain} instead groups the two larger models by their first disagreement.

\begin{table}[!htb]\centering
\caption{All 35 pairs with one switch, grouped by the change in absolute forecast error at that switch. Start is relative to each model's nominal rate. Counts show how many corrected runs had lower final loss. Gain is raw minus corrected NLL in nats per token, so positive values favor correction.}\label{tab:cutrates}\par\medskip
\arr{1.08}
\begin{tabular*}{\linewidth}{@{\extracolsep{\fill}}llrrrrrr@{}}
\toprule
& & & \multicolumn{3}{c}{Lower loss at step 200} & \multicolumn{2}{c}{Median paired gain}\\
\cmidrule(lr){4-6}\cmidrule(l){7-8}
Error & Start & Pairs & Primary & Secondary & Both & Primary & Secondary\\
\midrule
Larger & $0.5\times$ & 3 & 1 & 1 & 1 & $-0.001401$ & $-0.001365$\\
 & $1\times$ & 7 & 3 & 4 & 1 & $-0.001157$ & $+0.003226$\\
 & $2\times$ & 8 & 6 & 7 & 6 & $+0.002566$ & $+0.006230$\\
 & All & 18 & 10 & 12 & 8 & $+0.000506$ & $+0.003658$\\
\midrule
Smaller & $0.5\times$ & 7 & 6 & 5 & 4 & $+0.001938$ & $+0.001356$\\
 & $1\times$ & 3 & 2 & 1 & 1 & $+0.000659$ & $-0.000482$\\
 & $2\times$ & 7 & 6 & 3 & 3 & $+0.000728$ & $-0.001208$\\
 & All & 17 & 14 & 9 & 8 & $+0.000728$ & $+0.000433$\\
\bottomrule
\etab
\end{table}

\begin{figure}[!htb]\centering
\includegraphics[width=.98\linewidth]{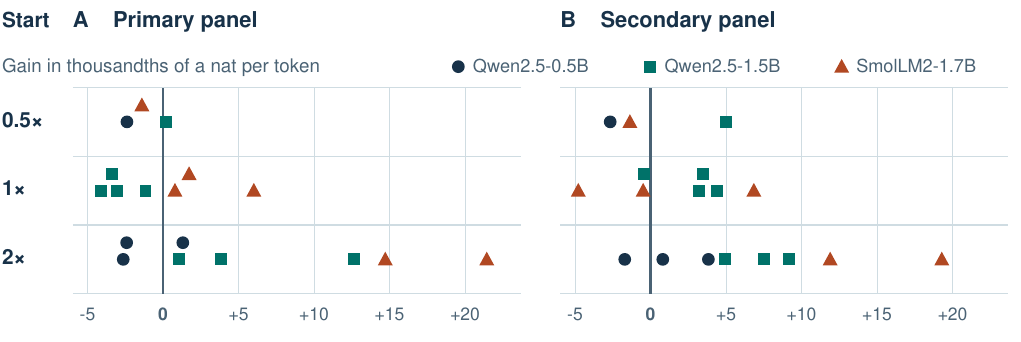}
\caption{The 18 pairs with larger forecast error. Each point represents one pair on the indicated validation panel. Points to the right of zero favor correction. Vertical offsets separate nearby points.}\label{fig:cutrates}
\end{figure}

\textbf{How large were the differences?} Across the 18 pairs (Figure~\ref{fig:cutrates}), the median primary gain was $+0.000506$ nats per token. At twice the nominal rate the median was $+0.002566$. At both lower rates it was negative. We computed each median from the paired differences, giving equal weight to every pair, including those where the cut hurt.

\textbf{What can explain the pattern?} Model composition also varied. At the nominal rate all three SmolLM2 runs improved on the primary panel, while all four Qwen2.5-1.5B runs worsened. We selected these groups after training, and the same seeds appear at different rates. The comparison cannot separate the effects of the starting rate, model and timing of the cut.

\clearpage
\subsection{Why can the controller ignore half the correction?}\label{sec:half}

The controller trusts a raw forecast only when it is large enough relative to recent errors. The same errors determine the size of the correction. This link limits how far a trusted forecast can move.

\begin{proposition}[Sign preservation under partial correction]\label{prop:half}
Fix the controller state. At a reliable observation let $m$ and $A$ be the signed and absolute error averages before the decision. Assume both averages use the same past observations and the same nonnegative weights. Suppose $|p|>\max(\tau,\rho A)$ for $\rho>0$. For $0\le w\le\rho$ and $0\le\lambda\le1$, the revised forecast $z=p+w\lambda m$ has the sign of $p$. Moreover, if $|p|>\tau+w\lambda A$, the forecast remains in the same outer interval and the action is unchanged.
\end{proposition}
\begin{proof}
Writing $a_j$ for the common weights and $e_j$ for the raw residuals gives
\[
 |m|=\left|\sum_j a_j e_j\right|\leq \sum_j a_j|e_j|=A,\qquad
 |z-p|\leq w\lambda A\leq\rho A<|p|.
\]
Thus $z$ cannot reach or cross zero. Under the stronger margin, $|z|\geq |p|-w\lambda A>\tau$. The gate and all other state inputs are fixed, so the two forecasts induce the same action.
\end{proof}

\textbf{The boundary is sharp for sign preservation.} For any $w>\rho$ choose $\lambda=1$, past errors all equal to $A>0$ with normalized weights, and $\max(\tau,\rho A)<-p<wA$. Such a $p$ exists for sufficiently large $A$. Then $p<0$ and $z>0$. A larger weight therefore has no uniform sign guarantee under these assumptions.

\textbf{What can still change?} Here $\rho=0.5$. A positive forecast of $1.2\tau$ can fall to $0.8\tau$ at half strength if $m=-0.8\tau$, $A=0.8\tau$ and $\lambda=1$. Both forecasts are positive. With no priority cut, the raw forecast prompts a cut and the revision a hold. A negative forecast entering the neutral interval can similarly cancel a raise. The proof alone therefore cannot establish identical training.

\textbf{How many decisions does the bound explain?} We reconstructed 1,800 decisions on 90 raw paths of the two larger models. Both error averages used the same history throughout. A skipped update to the signed average could invalidate $|m|\leq A$ (Appendix~\ref{app:a}).

Of 1,487 reliable forecasts, 1,475 (99.19\%) satisfied $|p|>\tau+\tfrac12\lambda A$. For these decisions Proposition~\ref{prop:half} guarantees that half correction preserves the action. The bound covered 783 of 792 reliable forecasts on Qwen2.5-1.5B (98.86\%) and 692 of 695 on SmolLM2-1.7B (99.57\%).

\textbf{What happened in the remaining 12 cases?} Seven forecasts stayed in their original interval. Five moved from negative to neutral, all on Qwen2.5-1.5B. In all five, sensitivity was at most 0.015, so the raw rule already held the multiplier steady. At the 313 observations that failed the reliability test, the controller ignored the forecast. Thus every increment was unchanged. The induction in Proposition~\ref{prop:set} gives the same training path as raw feedback.

\textbf{Why count runs and average errors separately?} At half strength, mean absolute error fell in 43 of 45 Qwen runs and 21 of 45 SmolLM2 runs. Across runs the means rose from 1,575 to 1,917 and from 2,011 to 2,026 millionths of a nat per token, respectively. One Qwen Sports run (seed 31043, $2\times$) alone added 18,431 millionths to the sum of the 45 run-level errors.

\clearpage
\subsection{How far can we change the forecast without changing training?}\label{sec:weights}

Suppose we use half the correction at \emph{every} decision. This policy differs from changing the forecast once. We can still check whether it reproduces either observed run. Study III records the movement norms needed to reconstruct the correction on both paths. We therefore use its 90 pairs.

At a fixed state $x_i$, write $p_i$ for the raw forecast and $\widehat y_i$ for the fully corrected one. Let $U_i(x_i,z)$ denote the increment selected for forecast $z$. For a common weight $w\in[0,1]$, set $z_i(w)=p_i+w(\widehat y_i-p_i)$. For either recorded path $P$, form
\[
 I_P=\bigcap_{i=1}^{20}\{w\in[0,1]: U_i(x_i^P,z_i(w))=u_i^P\}.
\]
\textbf{Why the test is exact.} By the induction in Proposition~\ref{prop:set}, $w\in I_P$ is necessary and sufficient to repeat that path's state and action sequence. At a fixed state, earlier checks either force an action or pass control to the forecast rule. Each possible increment then occupies an interval of forecast values. The inverse image under the affine map $z_i$ is an interval, and so is their intersection. The raw interval contains zero and the corrected interval contains one. We evaluate each threshold separately to respect strict inequalities.

\begin{figure}[!htb]\centering
\includegraphics[width=.96\linewidth]{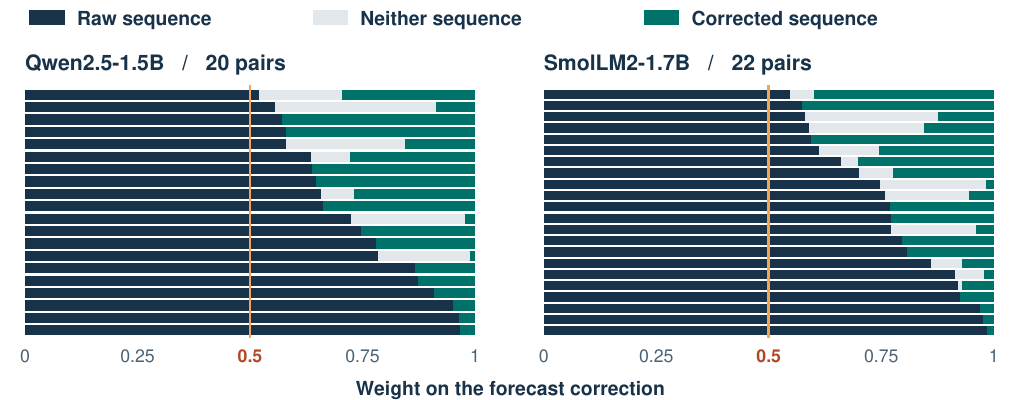}
\caption{Each row shows one pair with different decisions, sorted by the upper end of the raw interval. The gold line marks half correction. Gray regions require a different sequence, whose final loss is unknown. The other 48 pairs reproduce both sequences for every weight. Endpoint inclusion is recorded separately in the data.}\label{fig:weights}
\end{figure}

\textbf{From one weight to all weights.} Algorithms with discrete choices can have regions of invariant behavior \citep{balcan}. Here the state includes the optimizer's memory. We reconstruct the forecast separately on each path, testing both thresholds and every interval between consecutive boundaries. A weight outside both paths requires a new run to measure its outcome.

\textbf{Where the logs stop.} For 23 of the 42 divergent pairs the two intervals together cover every weight. For the other 19 there is a gap. In the first Qwen row, for example, the raw sequence persists through $w\approx0.5194$ and the corrected sequence starts just above $0.7042$ (rounded). At $w=0.75$, 21 of the 42 pairs reproduce the raw sequence, 14 reproduce the corrected sequence and seven match neither. We assign no outcome to those seven. These retrospective intervals use the stored scalar values and ideal arithmetic. They do not measure performance on new runs.

\clearpage
\subsection{Does a single correction work when we train again?}\label{sec:gpu}

Proposition~\ref{prop:set} concerns a fixed path. On the same RTX 5090 Laptop GPU, we asked whether the original switches survived a change from Linux to Windows and whether the minimum set still reproduced each newly recorded path. We ran 51 training jobs on Qwen2.5-0.5B, each for 200 updates.

\textbf{Fixed steps (24 runs).} We selected the three reversals in Table~\ref{tab:reversals} and three primary gains, one per topic. Each pair originally required one correction. Before rerunning the six cases we fixed the step and four policies per case. One used raw forecasts throughout and another used full correction. The other two used raw forecasts except at the fixed step, where they used either the corrected forecast or the observed loss change. That change was available before setting the next rate.

\textbf{Did the archived switches recur?} In all six cases the raw policy held at the selected step. Both one-step policies also held and reproduced the raw run throughout. Three forecasts failed the reliability test. In the other three, neither revision called for a cut or permitted a raise. In five cases even full correction reproduced the raw run. In the sixth, full correction first changed an action at step 81, whereas the archived switch was at step 62.

\textbf{Exploratory follow-up (27 runs).} We added three pairs, tested half correction in all nine cases and forced cuts at the six archived steps. On the three new paths with switches we also tested correction at just those switches and the observed change at the first one (Appendix~\ref{app:gpu}). These runs reused seeds and examples.

\textbf{A new switch on the same data.} At step 81 on Sports (seed 30043, nominal rate), the raw forecast was $-232.93$, the corrected forecast $+171.39$ and the observed change $+49.35$, in millionths of a nat per token. Correction reduced absolute error by 56.77\%. The controller cut the multiplier. Repeating training with the correction only at step 81 reproduced full correction. Substituting the observed change there did so too. Both runs matched all 200 applied rates, all 20 actions, all seven saved adapter hashes and all recorded evaluation scores of the fully corrected run.

\begin{figure}[!htb]\centering
\includegraphics[width=.96\linewidth]{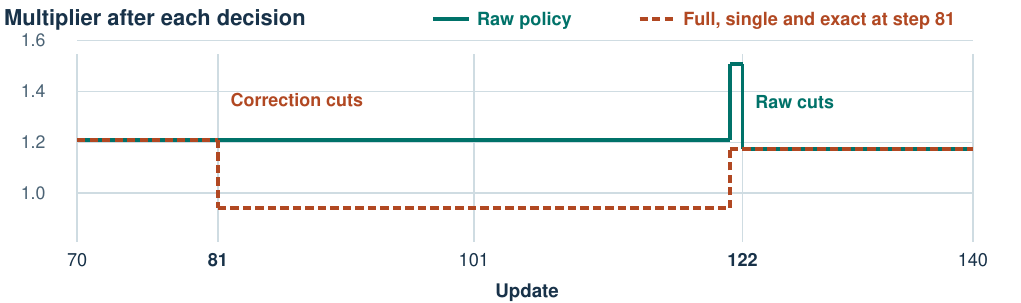}
\caption{Measured Windows runs on Sports. Both paths raised the multiplier at 121. The raw path cut at 122. On the corrected path the raw rule already called for a hold at 122, so a second correction was unnecessary. The multipliers rejoined to plotting precision while the model weights remained different.}\label{fig:hybrid}
\end{figure}

Final primary loss rose from 3.118642 to 3.118844 and secondary loss from 2.976001 to 2.977838. This small deterioration on both panels occurred at a newly identified switch. Six of nine Windows pairs tied. In the other three, correcting only at the new switches reproduced full correction.

\clearpage
\subsection{Can two runs differ in six actions because of one choice?}\label{sec:pairedmasks}

\begin{figure}[!htb]\centering
\includegraphics[width=.98\linewidth]{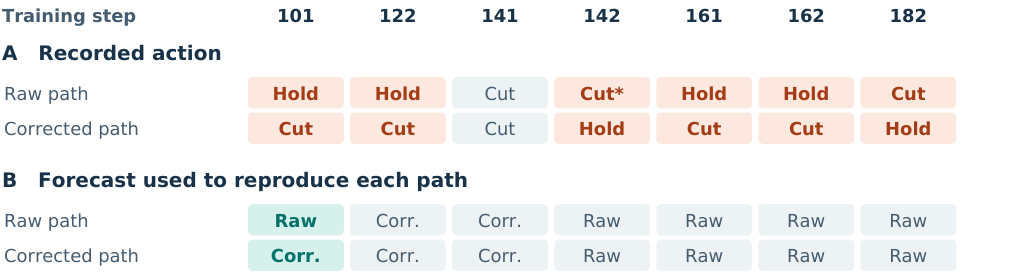}
\caption{SmolLM2-1.7B, seed 31041, twice the nominal rate. Panel A shows the recorded actions. Cut and Cut$^*$ denote log increments of $-0.25$ and $-0.42$. Panel B shows two schedules that reproduce these actions. Both select the corrected forecast at 122 and 141. Only the second selects it at 101. All omitted steps use raw forecasts and have matching observed actions. Each schedule reads its own state.}\label{fig:pairedmasks}
\end{figure}

Consider a pair of SmolLM2 runs on business news. The controllers took different actions at six steps. Reproducing the corrected run with the raw rule as the default requires three corrections. Yet we can reproduce \emph{both} runs with two schedules that differ only at step 101 (Figure~\ref{fig:pairedmasks}). The distinction is between choosing a forecast source and the action that forecast triggers.

\textbf{What must differ?} At each monitored step, a schedule selects either the raw rule $R$ or the corrected rule $C$. Fix the assumptions of Proposition~\ref{prop:set}. For each observed path $P\in\{R,C\}$ define
\[
 S_P=\{i:R_i(x_i^P)\ne C_i(x_i^P)\}.
\]
Thus $S_C=S$ from Section~\ref{sec:proof}. At a step in $S_R$, reproducing the raw path requires the raw rule. At a step in $S_C$, reproducing the corrected path requires the corrected rule.

\begin{proposition}[Minimum number of different forecast choices]\label{prop:pairedmasks}
Among pairs of time-indexed schedules that reproduce the two respective state and action sequences, the minimum number of steps at which they select different rules is $|S_R\cap S_C|$.
\end{proposition}
\begin{proof}
Every step in the intersection forces opposite choices. To attain this lower bound, select $C$ on $S_C$ for the corrected path and on $S_C\setminus S_R$ for the raw path. Select $R$ elsewhere. These schedules satisfy every forced choice, so induction along each path reproduces all recorded actions and states. They differ exactly on the intersection. At the first disagreement the states still coincide, so that step belongs to both sets. If one different choice suffices, it must occur there.
\end{proof}

\textbf{How often does one choice suffice?} We reconstructed both rules at 3,600 recorded states in the 90 larger-model pairs. The other 45 pairs lack the required movement norms on the raw path. Of 42 divergent pairs, only 10 differed in one observed action. Yet 33 could be reproduced with one different forecast choice (15 of 20 Qwen and 18 of 22 SmolLM2 pairs). Eight needed two and one needed three. The other 48 pairs needed none.

\textbf{What is gained by allowing a shared continuation?} Of the 42 pairs, 22 could use the raw rule after the first disagreement and 24 could use the corrected rule. Fourteen qualified both ways, leaving $22+24-14=32$ distinct pairs. The example above is the sole additional pair requiring a mixture. The schedules are specific to each pair and chosen after training. A shared rule can produce different actions on different states. We have not tested these mixed schedules in fresh training runs.

\clearpage
\section{What can final loss hide?}

A model can finish with lower loss on the training topic after temporarily losing ground on other text. To see when that happens, we examine the first few updates as well as the final one. Study II compared four methods at one tenth and ten times the nominal rate on the same 15 seed--topic pairs (Table~\ref{tab:stress}).

\begin{table}[!htb]\centering
\caption{Study II stress test. Mean final primary loss.}\label{tab:stress}\par\medskip
\arr{1.17}
\begin{tabular*}{\linewidth}{@{\extracolsep{\fill}}lrrrr@{}}
\toprule
Starting rate & AdamW & One-sided & Bidirectional, raw & Bidirectional, live\\
\midrule
$0.1\times$ &3.04477&3.06193&2.96515&2.96470\\
$10\times$ &7.70959&5.49294&3.03611&3.02379\\
\bottomrule
\etab

\end{table}

The live multiplier averaged 3.30 at $0.1\times$ and 0.197 at $10\times$. Live control beat AdamW and the one-sided controller in all 15 pairs at each extreme. At $0.1\times$, final loss still exceeded the nominal result.

The two extremes illustrate why we check forecasts and outcomes separately. At $0.1\times$, correction reduced forecast error by 40.51\%, yet 14 of 15 paired outcomes were identical. At $10\times$, forecast error rose by 37.37\% while the controller recovered much of the lost performance. It also had access to gradients and the guard signal.

\begin{figure}[!htb]\centering
\includegraphics[width=\linewidth]{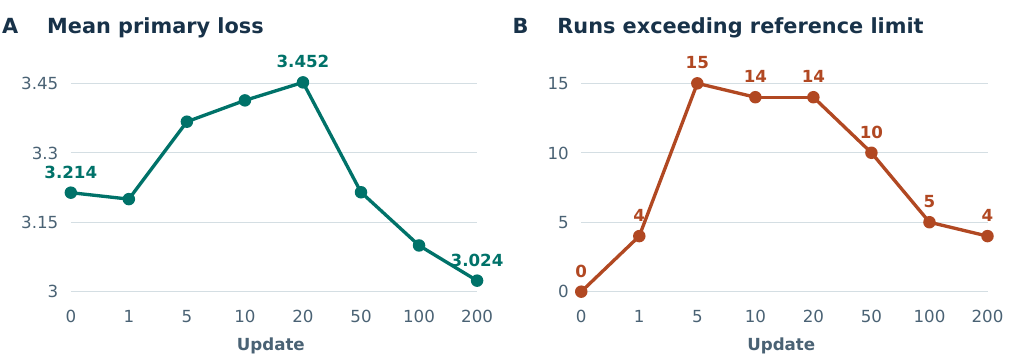}
\caption{Live bidirectional control at $10\times$. A lower primary loss is better. The right panel counts runs exceeding the 1\% perplexity ceiling on either independent reference panel. Horizontal positions represent observed checkpoints, with unequal intervals in training time.}\label{fig:recovery}
\end{figure}

The recovery came late. At $10\times$, four live runs exceeded the reference ceiling after one update. By step five all 15 exceeded it on both reference panels (Figure~\ref{fig:recovery}). Mean target loss reached 3.452 at step 20 and fell below its initial value by step 200. At that final checkpoint, 4 corrected runs, 5 raw runs and all 15 AdamW runs still exceeded the ceiling on at least one panel.

At $10\times$, 125 of 210 live reference checks failed. All 630 main live checks and 210 low-rate checks passed. The first update precedes all feedback. Later recovery cannot establish that a method protected the model throughout fine-tuning.

\subsection{What if we limit the first five steps?}

Study III repeated the $10\times$ test on Qwen2.5-0.5B with packed inputs. No run breached the reference limit at step one, even without protection. By step five, all 15 unprotected runs and 13 of 15 with only step one capped had breached it.

\begin{table}[!htb]\centering
\caption{Study III at $10\times$. Counts are out of 15 runs per row. \emph{Through 5} counts any breach in the first five updates. The other step columns count breaches at that checkpoint. The final column reports mean primary NLL at step 200.}\label{tab:prefix}\par\medskip
\arr{1.14}
\begin{tabular*}{\linewidth}{@{\extracolsep{\fill}}lrrrrrrr@{}}
\toprule
Limit & Step 1 & Through 5 & Step 6 & Step 10 & Step 20 & Step 200 & NLL\\\midrule
None &0&15&13&13&14&1&3.63893\\
RMS, step 1 &0&13&14&15&15&6&3.67067\\
RMS, steps 1--5 &0&0&0&7&15&0&3.56445\\
Rate, steps 1--5 &0&0&0&7&15&0&3.56691\\\bottomrule
\etab
\end{table}

Both five-step caps delayed the problem. No capped run in these two groups exceeded the limit through step six. We did not observe steps seven to nine. Seven runs in each group exceeded it at step ten and all did at step 20. By step 200 every run had recovered. Checking only the first five steps and the endpoint would have missed all these breaches.

The two caps produced identical early breach counts. At step one, the coefficient of variation in direction RMS across 15 uncapped runs was just 0.042\%. The two caps therefore imposed nearly the same initial constraint. Their equivalence beyond this setting remains open.

Among 90 larger-model pairs, only one breached the limit (Qwen Sports, seed 31043, $2\times$). At step 100 both controllers showed reference perplexity increases of 177.31\% and 165.56\% on the two panels. Their first disagreement came later, at step 182. Both recovered by step 200. Safety between checkpoints remains unknown.

\subsection{How much does a raise change the applied rate?}\label{sec:cap}

A request for a larger step can take effect immediately, later or only after a cap expires. After step two, both forecasts called for a 24.61\% raise in 53 of the 90 larger-model runs. We compared each raise with holding the multiplier at one. We used the same cap and recorded direction up to the first difference in applied rate or step five, whichever came first (Appendix~\ref{app:cap}).

\begin{table}[!htb]\centering
\caption{First difference in the applied rate after a raise versus a hold. The last two columns measure the percentage increase at step three relative to holding, including zeros. The matched rows reuse runs from the first three rows.}\label{tab:rateeffects}\par\medskip
\arr{1.12}
\begin{tabular*}{\linewidth}{@{\extracolsep{\fill}}lrrrrrrrr@{}}
\toprule
& & & \multicolumn{4}{c}{First difference} & \multicolumn{2}{c}{Step 3 increase}\\
\cmidrule(lr){4-7}\cmidrule(lr){8-9}
Sample & Start & Raises & Step 3 & Step 4 & Step 5 & None through 5 & Mean & Median\\\midrule
All & $0.5\times$ & 17 & 17 & 0 & 0 & 0 & 24.61\% & 24.61\%\\
 & $1\times$ & 18 & 12 & 3 & 1 & 2 & 2.25\% & 0.66\%\\
 & $2\times$ & 18 & 0 & 0 & 0 & 18 & 0.00\% & 0.00\%\\
\midrule
Matched & $0.5\times$ & 17 & 17 & 0 & 0 & 0 & 24.61\% & 24.61\%\\
 & $1\times$ & 17 & 11 & 3 & 1 & 2 & 2.37\% & 1.07\%\\
 & $2\times$ & 17 & 0 & 0 & 0 & 17 & 0.00\% & 0.00\%\\
\bottomrule
\etab
\end{table}

\textbf{When did the cap matter?} At half the nominal rate, all 17 raises took full effect immediately. At twice the nominal rate, even the smaller proposal reached the cap at every step through step five. At the nominal rate, 12 of 18 raises changed the next rate, but the cap limited every increase. Averaged over all 18, the increase was just 2.25\%. Four raises took effect later. Two had no effect through step five.

\textbf{Within each model.} In 17 groups matched on model, topic, seed, initial adapters and text, a raise occurred at all three rates. At the nominal rate the mean increase was 2.15\% for Qwen (seven groups), 2.53\% for SmolLM2 (ten groups) and 2.37\% overall. All groups saw the full increase at half the rate and none through step five at twice the rate. This check reuses 51 raises (Table~\ref{tab:capsteps}B).

This comparison isolates what a cap can do to a raise. It cannot explain the 69 forecast disagreements. The first occurred at step 41, long after the cap expired. Both forecasts agreed on all 53 early raises.

\section{What does feedback cost?}

Most of the cost came from measuring the model. In Study II we measured a gradient, a loss change and a guard value at 20 steps per run. Adjacent steps shared a loss reading (Table~\ref{tab:cost}).

\begin{table}[!htb]\centering
\caption{Training-loop time per 200 updates on one RTX 5090 Laptop GPU. Separate operational measurements, averaged over three repetitions. The small negative difference for one-sided replay is within the scale of run-to-run variation. There is no stripped-down timing for bidirectional replay in Study II.}\label{tab:cost}\par\medskip
\arr{1.16}
\begin{tabular*}{\linewidth}{@{\extracolsep{\fill}}lrrrr@{}}
\toprule
&\multicolumn{2}{c}{Study I}&\multicolumn{2}{c}{Study II}\\
\cmidrule(lr){2-3}\cmidrule(lr){4-5}
Method & Seconds & Overhead & Seconds & Overhead\\
\midrule
AdamW &2.403& --- &2.389& ---\\
One-sided live &3.110&29.4\%&3.073&28.6\%\\
One-sided replay &2.402&$-0.1$\%&---&---\\
Bidirectional, raw &---&---&5.558&132.6\%\\
Bidirectional, live &---&---&5.536&131.7\%\\
\bottomrule
\etab

\end{table}

Monitor and guard forward passes took about 2.44 seconds. Monitor gradients took another 0.60 seconds. Updating the feedback itself took just 0.015 seconds. Removing the moving average would leave almost all of the monitoring cost in place.

With logging, all 45 live runs and 44 scheduled AdamW runs reached the target drop of 0.21790 in primary loss. Among successful runs, the first qualifying checkpoint took 3.84 and 1.59 seconds on average, respectively. These groups differ in size. We found no evidence of a speedup.

\begin{table}[!htb]\centering
\caption{Study III. Mean seconds per 200 updates over five randomized timing repetitions per cell. Protected runs use the adaptive proposal and a cap, with no monitor. Setup and offline evaluation are excluded.}\label{tab:time3}\par\medskip
\arr{1.1}
\begin{tabular*}{\linewidth}{@{\extracolsep{\fill}}llrrrr@{}}
\toprule
Model & Rate & AdamW & Scheduled & Protected & Live\\\midrule
Qwen2.5-1.5B & $1\times$ &3.951&3.975&3.982&11.953\\
 & $2\times$ &4.048&4.016&3.973&12.113\\
SmolLM2-1.7B & $1\times$ &4.349&4.360&4.314&12.229\\
 & $2\times$ &4.366&4.264&4.260&12.232\\\bottomrule
\etab
\end{table}

Live control took 2.80 to 3.03 times as long as AdamW on the larger models (Table~\ref{tab:time3}). Each live run used 20 monitor gradients, 120 forward batches and 21 guard evaluations. We timed one development stream per model on one device. All methods recorded diagnostics and checkpoints. Unfused AdamW reconstructed its direction for logging.

\section{What can we learn from a change in the rate?}

\subsection{The same correction can lead to different outcomes}
A correct warning can prompt a harmful cut. A false alarm can help at a high starting rate. One switch isolates one choice with raw feedback thereafter. Several switches generally reveal only their combined effect under that rule (Appendix~\ref{app:switch}).

\textbf{How large were the gains?} At twice the nominal rate, 10 of 30 pairs gained more than 0.005 nats per token on both panels, including eight SmolLM2 pairs. At the nominal rate none did. This exploratory comparison includes unchanged pairs (Table~\ref{tab:mag}). Only seven groups diverged at both rates (Appendix~\ref{app:panels}).

\textbf{Why only two gains at the nominal rate?} The panels disagreed in eight of the 12 divergent pairs and both favored the raw controller in two. At twice the nominal rate, they disagreed in just one of 20 divergent pairs.

\textbf{Could smaller steps explain the gains?} On the two larger models, correction chose a smaller multiplier at the first disagreement in 41 of 42 divergent pairs. A controller that cuts just as often and by the same amount might also help when the starting rate is high. A direct test would preserve the number and size of cuts while choosing their timing independently of forecast errors. We would compare the applied rates, total parameter movement and final loss on both panels. We did not run that control, so the value of timing the cuts using forecast errors remains unknown.

\textbf{What role did raises play?} Both forecasts supported all 246 observed raises. In two other cases the raw forecast called for a raise and the correction triggered a cut. Disabling raises changed choices in 88 of 90 runs while leaving the fraction of eligible crossings that changed the multiplier at 92\%.

A raise preceded the first disagreement in 41 of 42 runs, 68 of 69 disagreements overall and 73 of 75 eligible crossings (Appendix~\ref{app:rules}). Two crossings before any raise are too few to tell whether raises made later disagreements more likely.

At the nominal rate, two-thirds of early raises changed the next rate, yet the median increase was only 0.66\%. The limits were calibrated at that rate. Their effect on later decisions through the training history remains open.

\subsection{What should a practitioner measure?}

\textbf{When evaluating a forecast,} save the prediction and observed change for the same step. Record the multiplier, proposed rate, cap and applied rate for the following step. A controller can request a larger update without changing the model's next move.

\textbf{When evaluating training,} compare every matched pair, including ties. Specify when protection must hold and check intermediate steps. Every run with a five-step cap in Table~\ref{tab:prefix} breached the limit and later recovered. Time the monitoring and the correction separately.

\subsection{Limits of the evidence}

We tested two model families on one dataset, with one adapter rank and 200 updates. Each seed changes both initialization and training data. The five seeds per model share evaluation panels. The 135 pairs document behavior on these tasks, and their count overstates the number of independent replications. Packing, calibration and protection also vary across studies.

The raw and corrected pair isolates the signed correction within this controller. Comparing one-sided and bidirectional policies also changes sensitivity, memory, precision and the guard. Ranking the alternative rules in Appendix~\ref{app:rules} would require complete matched runs. The scheduled baseline knows the horizon, and the hypergradient baseline had a small tuning grid.

Short blocks measure next-token prediction. They cannot establish downstream accuracy or broad retention. Small panels and spaced checkpoints can miss damage. The supplement implements the scalar controller. Independent training and rescoring require the trainer, article text and model weights, which are outside the archive.

Rankings depend on the task and tuning budget \citep{fair,benchmark,ctrl}. Warm-up can allow higher rates \citep{warmup}, and annealing can reduce tuning sensitivity \citep{anneal}. Future comparisons should give independently tuned schedules the same training time.

\clearpage
\section{Conclusion}
An optimizer can correct its prediction error and still choose a worse learning rate. At step 42 in the opening example, the corrected forecast anticipated the rise in loss. The resulting cut increased final primary loss from 2.837184 to 2.840355. The later disagreement at step 101 followed from that one choice.

\textbf{What is new.} We give an exact test for when two completed runs reveal the effect of a single forecast choice. At each state on the corrected path, we ask whether the original forecast would change the action. Under the assumptions of Proposition~\ref{prop:set}, the steps where it would do so form the smallest set of corrections needed to reproduce the entire path. When there is one such step, the final loss difference includes every later consequence of that choice.

\begin{table}[!htb]\centering
\caption{How the comparison changes with the question. A gain means that correction lowered final validation loss. The last two rows use the same 35 pairs and score accuracy at the single switch.}\label{tab:evidence}\par\medskip
\arr{1.15}
\begin{tabular*}{\linewidth}{@{\extracolsep{\fill}}p{.29\linewidth} p{.335\linewidth} p{.315\linewidth}@{}}
\toprule
Question & Finding & Interpretation\\
\midrule
Did lower average forecast error predict a gain? & Primary loss fell in 26 of 85 pairs with lower error (30.59\%) and 15 of 50 with higher error (30.00\%). & The pooled rates depend on the model mix and scoring window. They do not establish equivalence.\\[4pt]
How often did one correction suffice? & Actions differed in 59 of 135 pairs. One correction sufficed in 35. In 21 of these, actions differed more than once. & Counting differences in actions can overstate how many corrections were needed.\\[4pt]
Did gains occur more often with a better forecast? & On the primary set, yes (14/17 versus 10/18). On the secondary set, the order reversed (9/17 versus 12/18). & All three cases where a better forecast preceded higher primary loss occurred on Qwen2.5-0.5B.\\[4pt]
How often did both sets favor correction? & 8/17 (47.06\%) with a better forecast and 8/18 (44.44\%) with a worse one. & The gap was 2.61 percentage points, calculated from the unrounded fractions.\\
\bottomrule
\etab
\end{table}

\textbf{How many choices must differ between two runs?} We also let both schedules vary while requiring each to reproduce its recorded path. A different forecast choice is necessary exactly where the two rules disagree on both recorded states (Proposition~\ref{prop:pairedmasks}). One different choice sufficed in 33 of 42 divergent pairs on the larger models, although only 10 pairs differed in just one action. In 32 of the 33, both runs could then follow a single rule. Only one pair required a mixture of rules. Its actions differed six times (Figure~\ref{fig:pairedmasks}). We reconstructed these schedules after training.

\textbf{What carries over?} In 51 follow-up runs after a software change, none of six selected disagreements recurred at its original step. In all three newly divergent pairs, correcting only at the new switches reproduced full correction at every saved checkpoint. In one case even the exact loss change prompted a cut that increased final loss by 0.000202 and 0.001837 nats per token on the two sets.

\textbf{What this means for training.} A forecast describes the current update. The value of the next learning rate depends on what happens afterward. To evaluate a controller, measure forecast error, check which actions changed and compare the resulting losses on unseen data. The groups differ in model mix and starting rates, so their comparison cannot isolate the effect of accuracy itself. Our test explains a recorded outcome. It cannot predict which choice will help a new run. With one dataset and five seeds per model, the average benefit remains uncertain.

\paragraph{Reproducibility.} Appendix~\ref{app:c} describes how to check the analyses from saved measurements. Run \texttt{single\_switch.py} for Figure~\ref{fig:single}, \texttt{paired\_masks.py} for the paired schedules and \texttt{hybrid\_check.py} for the follow-up.

\clearpage
\appendix
\section{Reconstructing the controllers}\label{app:a}

\textbf{One-sided response.}
In Study I the monitor gradient $H$ is refreshed at $w=1,21,\dots,181$ and reused for the second forecast. Let $I_t$ contain indices completed before step $t$ from $\{w,w+1\}$ within the current window. For $\epsilon=10^{-8}$ and $n_i=|y_i|+|p_i|$, define
\begin{equation}
 R_t=\frac{[\sum_{i\in I_t}e_i]_+}{\max(\sum_{i\in I_t}n_i,\epsilon)},\qquad
 z_i=\frac{[e_i]_+}{\max(n_i,\epsilon)},\qquad c_t=2^{-\kappa_tR_t}.
\end{equation}
Until both errors arrive, $\kappa_t=1$. Then $\kappa_t=0.5+\min(z_w,z_{w+1})/\max(z_w,z_{w+1},\epsilon)$. The triangle inequality gives $R_t\leq1$, so $2^{-1.5}\leq c_t\leq1$. Each new window starts at one. With attenuation disabled, $c_t=1$ throughout.

The legacy comparator mixes the current gradient into the bias-corrected first moment at weight $[-a_t]_+/4$ before division by the Adam denominator. If $a_t<-0.25$, $h_t>0.25$ and a previous moment exists, it restarts both moments and their age. The simplified rules leave direction and memory unchanged.

\textbf{Bidirectional response.}
In Studies II and III, the first two updates of each window use a fresh mixed-precision gradient $H$. We evaluate monitor loss in FP32 using promoted BF16 weights. Promotion cannot restore lost precision. The mixed-precision guard measures the change $B$ in guard NLL since initialization. Let $P$ denote the selected forecast. Set $S=0$ initially and $S=\cos(g_t,d_{t-1})$ thereafter. Let $v_{\mathrm{last}}$ be the previous measured movement. The reference movement is the larger of $10^{-8}$ and 5\% of that previous movement. The correction factor is the ratio of current to reference movement, capped at one.
\[
  v_t=\eta_t\,\lVert d_t\rVert_2,\qquad
  v_{\mathrm{ref}}=\max(10^{-8},\,0.05\,v_{\mathrm{last}}),\qquad
  \lambda_t=\min(1,\,v_t/v_{\mathrm{ref}}).
\]
We apply no correction on the first observation or when $v_t < 10^{-8}$. In the latter case the signed EMA stays unchanged. The absolute-error EMA starts at $|e_1|$ and weights each new measurement by $0.5$.

Both variants require prior history, $v_t \geq 10^{-8}$ and $|p_t|$ above both $\tau=10^{-5}$ and half the previous absolute-error EMA for eligibility. The first matching row of Table~\ref{tab:rule} sets $u_t$.

\begin{table}[!htb]\centering
\caption{Studies II and III. Decision order after a monitored update. The prior increment starts at zero. With no measurement, the multiplier and most recent measured increment carry forward. The guard threshold is distinct from the evaluation ceiling.}\label{tab:rule}\par\medskip
\arr{1.07}
\begin{tabular*}{\linewidth}{@{\extracolsep{\fill}}p{0.78\linewidth}r@{}}
\toprule
Condition & Increment\\
\midrule
$B\geq\ln(1.008)$ & $-0.65$\\
$h_t>0.75$ & $-0.50$\\
$S<-0.015$ & $-0.42$\\
Eligible and $P>\tau$ & $-0.25$\\
Eligible, $S>0.015$, $P<-\tau$, $B<0.004$, prior measured increment $\geq0$ & $+0.22$\\
Otherwise & $0$\\
\bottomrule
\etab

\end{table}

\textbf{Early limits in Study III.} We fixed the nominal Qwen2.5-0.5B rate at 0.000675. For each larger model, we evaluated AdamW at 0.0003375, 0.000675 and 0.00135 on separate development data. We minimized reference violations first and mean final primary loss second. No candidate breached either limit. The chosen rates were 0.000675 for Qwen2.5-1.5B and 0.00135 for SmolLM2, at the upper edge of its grid.

At each of the first five steps, nine development runs at the nominal rate (three seeds per topic) gave a median realized RMS movement $B_i$ and a median applied rate $a_i^\star$. The rate cap gives $\eta_i=\min(\tilde{\eta}_i,\,a_i^\star)$. For the RMS cap, let $v$ be the proposed RMS movement. We use
\[
  v = \frac{|\tilde{\eta}_i|\,\lVert d_i\rVert_2}{\sqrt{N}},\qquad
  f_i = \begin{cases}
  \min\!\left(1,\,B_i/\max(v,\,10^{-12})\right) & \text{if } v > 0,\\
  1 & \text{if } v = 0.
  \end{cases}
\]
The multiplier stays in memory. All forecasts use the applied rate $\eta_i$.

\section{Why two forecasts can imply the same action}\label{app:bound}

Proposition~\ref{prop:bound} bounds changes at recorded states. It gives no bound on final loss. Here $G_t=0$ if a higher-priority rule applies or the forecast is ineligible.

Let $N$ be the number of measured decisions in this calculation, $C$ the number of interval crossings, $E$ the number of crossings with $G_t=1$, and $D$ the number of different next multipliers. With $C,E>0$ the observed frequency factors exactly as
\[
  \frac{D}{N}=\frac{C}{N}\,\frac{E}{C}\,\frac{D}{E}.
\]
This identity needs no independence assumption. If $C=0$ or $E=0$, then $D=0$. Ratios with zero denominators are undefined. We determine $G_t$ before comparing the two possible actions. An eligible crossing can still leave the action unchanged if an increase requires another condition that is absent.

To interpret $D/E$, let $E_{ij}$ count eligible transitions from raw interval $i$ to corrected interval $j$ and let $D_{ij}$ count those that changed the next multiplier. The response rate is a weighted average over observed transitions,
\[
 \frac{D}{E}=\sum_{i\ne j:\,E_{ij}>0}\frac{E_{ij}}{E}\,\frac{D_{ij}}{E_{ij}}.
\]
For the two larger models, grouping all other transitions together gives
$(67/75)\cdot(67/67) + (8/75)\cdot(2/8) = \text{69/75}$ (92\%). This is a descriptive identity. Eligibility requires $|p_t|>\tau$, so a neutral raw forecast cannot be eligible even if the corrected forecast leaves the neutral interval. Clipping could suppress a cut at the lower multiplier limit. No eligible decrease-to-increase transition was suppressed in these main runs.

For Qwen2.5-0.5B, 25 of the 50 crossings failed the reliability test. For Qwen2.5-1.5B the count was 39 of 72. For SmolLM2 it was 72 of 119, with five further crossings blocked by a higher-priority rule.

\section{Paired evidence and uncertainty}\label{app:b}

For each rate in Studies I and II, three independent development runs supplied multipliers. We assigned these donors cyclically by topic and seed before evaluation. The fixed control averaged eligible donor multipliers, excluding each window's initial step in Study I and only the first step in Study II. Replay applied the donor sequence in order. Monitoring work was retained for matched controls. Only separately timed operational runs removed unused work.

We pair by rate, seed and stream. Positive gains favor live control. We report percentile intervals from 10,000 resamples of pairs and separately of seed means. Two-sided sign tests omit ties. We apply Holm's adjustment \citep{holm} separately to the 21 contrasts in each main study and the six stress contrasts. Shared panels and donors limit the independence of signs. Five seed clusters provide limited precision. Table~\ref{tab:paired} reports selected contrasts.

\begin{table}[!htb]\centering
\caption{Selected planned contrasts for live control, in nats per target token. W/T/L counts wins, ties and losses for live. Off disables attenuation. The $0.1\times$ and $10\times$ rows belong to the separate stress family. Rounding can display a small positive bound as zero.}\label{tab:paired}\par\medskip
\begingroup\footnotesize\setlength{\tabcolsep}{2pt}\renewcommand{\arraystretch}{1.2}
\begin{tabular*}{\linewidth}{@{\extracolsep{\fill}}llrrrccr@{}}
\toprule
Study & Versus & Rate & W/T/L & Gain & Pair 95\% interval & Seed 95\% interval & Holm $p$\\
\midrule
I&Off&$2\times$&14/0/1&$+0.01417$&$[+0.0074,+0.0224]$&$[+0.0080,+0.0215]$&0.0166\\
I&Fixed&$2\times$&9/0/6&$+0.00276$&$[-0.0042,+0.0101]$&$[+0.0010,+0.0046]$&1.0000\\
I&Replay&$2\times$&8/0/7&$+0.00184$&$[-0.0061,+0.0109]$&$[-0.0046,+0.0084]$&1.0000\\
II&One-sided&$0.1\times$&15/0/0&$+0.09723$&$[+0.0900,+0.1041]$&$[+0.0908,+0.1034]$&0.0004\\
II&One-sided&$0.5\times$&14/0/1&$+0.00684$&$[-0.0004,+0.0118]$&$[+0.0006,+0.0109]$&0.0176\\
II&One-sided&$1\times$&13/0/2&$+0.00462$&$[-0.0001,+0.0087]$&$[+0.0010,+0.0077]$&0.1182\\
II&One-sided&$2\times$&15/0/0&$+0.03488$&$[+0.0255,+0.0440]$&$[+0.0298,+0.0399]$&0.0013\\
II&One-sided&$10\times$&15/0/0&$+2.46915$&$[+1.3130,+3.7334]$&$[+0.8136,+4.1247]$&0.0004\\
II&Raw&$0.1\times$&1/14/0&$+0.00044$&$[+0.0000,+0.0013]$&$[+0.0000,+0.0013]$&1.0000\\
II&Raw&$0.5\times$&3/10/2&$+0.00050$&$[-0.0004,+0.0016]$&$[-0.0003,+0.0014]$&1.0000\\
II&Raw&$1\times$&3/11/1&$+0.00279$&$[-0.0002,+0.0081]$&$[-0.0005,+0.0085]$&1.0000\\
II&Raw&$2\times$&4/7/4&$-0.00018$&$[-0.0010,+0.0006]$&$[-0.0007,+0.0003]$&1.0000\\
II&Raw&$10\times$&5/7/3&$+0.01232$&$[-0.0007,+0.0298]$&$[+0.0009,+0.0237]$&1.0000\\
II&Fixed&$0.5\times$&8/0/7&$-0.00110$&$[-0.0079,+0.0036]$&$[-0.0064,+0.0033]$&1.0000\\
II&Fixed&$1\times$&13/0/2&$+0.00413$&$[+0.0000,+0.0074]$&$[+0.0004,+0.0072]$&0.1182\\
II&Fixed&$2\times$&13/0/2&$+0.01181$&$[+0.0048,+0.0187]$&$[+0.0035,+0.0189]$&0.1182\\
II&Replay&$0.5\times$&9/0/6&$-0.00390$&$[-0.0115,+0.0014]$&$[-0.0093,+0.0009]$&1.0000\\
II&Replay&$1\times$&9/0/6&$+0.00082$&$[-0.0027,+0.0038]$&$[-0.0005,+0.0020]$&1.0000\\
II&Replay&$2\times$&5/0/10&$-0.00317$&$[-0.0094,+0.0023]$&$[-0.0089,+0.0022]$&1.0000\\
\bottomrule
\end{tabular*}\par\endgroup

\end{table}

The quality criterion for Studies I and II requires a gain over 0.013618645 nats per token, both lower bounds above zero, positive leave-one-seed and leave-one-stream estimates, and adjusted $p<0.05$. The margin was set at 5\% of the development improvement. The time target required a drop of 0.21789832 from each run's initial loss. The Study II substitutions, first disagreements and ranges are exploratory. Appendix~\ref{app:follow} describes the separate Study III follow-up.

\textbf{Study III.} The specified early endpoints compare any breach at step one and through step five. For the latter, 13 pairs breached with the one-step RMS cap alone and two pairs passed with both RMS caps. No pair breached with the five-step cap alone. Under an independent-pair model the exact two-sided discordance probability is $2/2^{13}=0.000244$. Shared seeds and panels limit that interpretation. The two five-step caps had no discordant pairs through step five. The larger-model decision counts and rate-specific summaries are exploratory and do not enter the planned tests.

\section{Forecast errors and decisions by starting rate}\label{app:rates}

\begin{table}[!htb]\centering
\caption{Each row covers 15 live runs and 300 monitored decisions. A positive reduction means smaller mean absolute error. The \emph{Improved} column counts runs with lower mean error. The last three columns count observations, using the definitions in Table~\ref{tab:boundary}.}\label{tab:rates}\par\medskip
\arr{1.2}
\begin{tabular*}{\linewidth}{@{\extracolsep{\fill}}llrrrrr@{}}
\toprule
Model & Rate & Reduction & Improved & Crossings & Eligible & Changes\\\midrule
Qwen2.5-0.5B & $0.5\times$ & $+32.19\%$ &14&11&6&6\\
& $1\times$ & $+33.48\%$ &13&18&8&6\\
& $2\times$ & $+16.24\%$ &13&21&11&10\\\midrule
Qwen2.5-1.5B & $0.5\times$ & $+20.38\%$ &12&15&7&6\\
& $1\times$ & $+15.67\%$ &11&22&9&7\\
& $2\times$ & $-60.04\%$ &10&35&17&15\\\midrule
SmolLM2-1.7B & $0.5\times$ & $-9.66\%$ &3&36&10&9\\
& $1\times$ & $-7.85\%$ &5&34&11&11\\
& $2\times$ & $-23.30\%$ &4&49&21&21\\\bottomrule
\etab
\end{table}

For each group we calculate $1-\sum_t |y_t-\widehat y_t|/\sum_t|y_t-p_t|$ over all its observations. Every run contributes 20 observations. A large absolute error carries more weight here than it does in a count of improved runs. Leaving out one seed at a time on Qwen2.5-1.5B gives reductions from $-55.22\%$ to $+6.14\%$. The positive estimate omits seed 31043, which includes the Sports run discussed in the main text. Across the same omissions, the SmolLM2 reduction remains negative.

\subsection{Does one seed explain the decision pattern?}

The large Qwen errors make it important to check whether the same run also drives the decision counts. We omitted each seed in turn, keeping all topics and rates together. Each calculation retained 36 runs and 720 observations. Table~\ref{tab:leave} gives the smallest and largest percentages over the five omissions. These ranges are sensitivity summaries, not confidence intervals.

\begin{table}[!htb]\centering
\caption{How often did the next multiplier change after omitting one seed? Each percentage uses the remaining observations for that model.}\label{tab:leave}\par\medskip
\arr{1.15}
\begin{tabular*}{\linewidth}{@{\extracolsep{\fill}}lrr@{}}
\toprule
Model & All decisions & Eligible crossings\\\midrule
Qwen2.5-0.5B &2.08--2.78\%&83.33--90.91\%\\
Qwen2.5-1.5B &2.64--3.47\%&81.48--88.00\%\\
SmolLM2-1.7B &4.17--5.00\%&96.77--100.00\%\\\bottomrule
\etab
\end{table}

Omitting one seed reversed the direction of the forecast error result for Qwen2.5-1.5B. The decision pattern remains stable. In every omission, at most one in twenty decisions changed, while more than four in five eligible crossings changed the multiplier.

\subsection{Study II at the two extreme rates}

The main decision analysis uses three starting rates per model. Table~\ref{tab:decisions} supplies additional counts for the two Study II stress conditions. At $10\times$, clipping alone removed nine apparent differences between actions. This is why we compare next multipliers after applying the limits.

\begin{table}[!htb]\centering
\caption{Study II. Replacing the corrected forecast at the same recorded state. Each run contributes 20 observations. The five rows following the total partition the measured decisions. The last two rows count improvements from adding the correction, evaluated on those same observations.}\label{tab:decisions}\par\medskip
\arr{1.17}
\begin{tabular*}{\linewidth}{@{\extracolsep{\fill}}lrrr@{}}
\toprule
Observation group & Main rates & $0.1\times$ & $10\times$\\
\midrule
Measured decisions &900&300&300\\
Forecast unchanged &45&15&15\\
Forecast changed within the same interval &805&280&185\\
Changed interval, same action &28&4&79\\
Changed action, same multiplier after clipping &0&0&9\\
Changed multiplier &22&1&12\\
\midrule
Absolute error decreased &531&190&122\\
Error decreased and multiplier changed &15&1&3\\
\bottomrule
\etab

\end{table}

\section{What can be reproduced from the logs?}\label{app:c}

Study I uses seeds 29041--29045, Study II uses 30041--30045 and Study III uses 31041--31045. Each seed is used across three topics. For Study III, we assigned disjoint records to roles and seeds before tokenization and excluded prior selections, normalized duplicates and shared ten-word spans. Each group ended once all tokenizers could supply 64 tokens. We discarded unused tails. Training data came from the training split, with separate held-out panels. The model-specific token prefixes can cover different amounts of the last article.

Study III includes all protection arms and the five arms in Table~\ref{tab:large} at all rates and seeds. We also include 80 separate timing measurements. All three studies used one RTX 5090 Laptop GPU.

Study I resolved a pilot discrepancy in projection branch execution order before confirmation. Pilot runs are excluded.

\subsection{How to check the decision counts}

For the 135 corrected runs at the three main rates, score both forecasts at steps $1,2,21,22,\ldots,181,182$. Use the stored loss change and apply the original rule twice, keeping the reliability flag and prior increment fixed. Multiply the current multiplier by the exponential of each increment and clip to $[0.1,10]$. Compare within $10^{-10}$. No forecast substitution changed the multiplier at steps one or two. Appendix~\ref{app:cap} compares raising with holding.

\subsection{How to check the first disagreement in Study II}

Match the 45 corrected and raw runs by seed, topic and starting rate. Compare the first disagreement predicted by substitution with the first difference between the two recorded multiplier sequences.

Through that decision, check agreement of the raw forecast, observed change, current multiplier, guard, training-loss increase, gradient sensitivity and eligibility. The new multiplier affects the next update.

\textbf{Two examples with a worse forecast.} In the first Business pair (Qwen2.5-0.5B, seed 30043, $2\times$), the raw forecast at step 21 predicted a drop of 0.000806. Correction predicted a rise of 0.000175. Loss fell by 0.000453. For step 22 the raw controller held its multiplier at one and the corrected controller cut it to 0.779. Final primary NLL was 2.82749 with the raw forecast and 2.82874 with correction.

In the second Business pair (Qwen2.5-1.5B, seed 31041, $2\times$), the raw forecast at step 101 predicted a drop of 0.000303. Correction predicted a rise of 0.000300. Loss fell by 0.000196. The corrected controller applied 77.88\% of the raw rate at step 102 and finished ahead by 0.00451 and 0.00046 on the two panels. We selected both examples after seeing the results to illustrate the distinction between an error and an outcome.

\textbf{Net error reduction in Table~\ref{tab:split}B.} For each pair $i$, score the raw and corrected forecasts on the same 20 updates of the corrected run. Let $D_i$ be the sum of raw absolute errors minus the sum of corrected absolute errors. The share for a group $G$ is $100\sum_{i\in G}D_i/\sum_{i=1}^{45}D_i$. Keep negative values. For the within-group percentage reduction, divide the group's net reduction by its total raw absolute error instead.

\subsection{How to check sensitivity to the starting rate}

Let $j$ index the seed--topic combinations and $r$ the starting rates. We write the final primary loss as $L_{jr}$. Each of the 15 combinations is represented at $0.5$, $1$ and $2$ times the nominal rate. Let $\bar L_r$ denote the average across combinations. We compute
\[
 R_{\rm means}=\max_r\bar L_r-\min_r\bar L_r,\qquad
 R_{\rm paired}=\frac{1}{15}\sum_{j=1}^{15}\bigl(\max_r L_{jr}-\min_r L_{jr}\bigr).
\]
The first quantity describes the variation in average outcomes. The second describes the average variation a user would see with the same initialization and training examples. For each measure the reported reduction is $1-R_{\rm live}/R_{\rm AdamW}$. Each set of three rates is matched before we calculate the second measure.

\clearpage
\section{Which part of the rule explains the 92\% response?}\label{app:rules}

Table~\ref{tab:rules} expands Table~\ref{tab:rule_short} by model. At each of 20 decisions per run we use the recorded multiplier, prior increment and error history. We never carry an alternative choice forward.

\subsection{What we changed}

The original rule in Table~\ref{tab:rule} requires more evidence for a raise than for a cut. We changed one part at a time, keeping the reliability test, higher-priority cuts and clipping to $[0.1,10]$ intact.

\textbf{Disable raises.} Replace the $+0.22$ log increment with zero, turning a raise into a hold.

\textbf{Disable forecast-triggered cuts.} Set only the $-0.25$ increment for $P>\tau$ to zero. Retain all other cuts.

\textbf{Remove the extra checks for raises.} Drop the tests on $S$, $B$ and the prior increment from the raise branch only. Once the forecast is eligible and earlier checks pass, $P<-\tau$ triggers a raise of $+0.22$ in log units.

\begin{table}[!htb]\centering
\caption{The left columns compare forecasts at eligible crossings. The right columns compare rules at 1,800 steps. The last column counts runs with a different choice under the corrected forecast.}\label{tab:rules}\par\medskip
\arr{1.12}
\begin{tabular*}{\linewidth}{@{\extracolsep{\fill}}lrrrrrrr@{}}
\toprule
& \multicolumn{4}{c}{Change the forecast} & \multicolumn{3}{c}{Change the rule}\\
\cmidrule(lr){2-5}\cmidrule(lr){6-8}
Rule & Qwen & SmolLM2 & Both & Rate & Raw & Corrected & Runs\\\midrule
Original & 28/33 & 41/42 & 69/75 & 92\% & 0 & 0 & 0/90\\
Raises disabled & 28/33 & 41/42 & 69/75 & 92\% & 248 & 246 & 88/90\\
Forecast cuts disabled & 1/33 & 1/42 & 2/75 & 2.67\% & 251 & 316 & 89/90\\
Raise checks removed & 33/33 & 42/42 & 75/75 & 100\% & 930 & 860 & 90/90\\
\bottomrule
\etab
\end{table}

\subsection{Why the two comparisons give different answers}

\textbf{Raises.} Disabling raises turned agreement on a raise into agreement on a hold at 246 steps across 43 of 45 Qwen2.5-1.5B runs and all 45 SmolLM2-1.7B runs.

\textbf{Cuts.} Without forecast-triggered cuts, 65 changes from hold to cut and two canceled cuts became agreements on a hold. The two changes from raise to cut became changes from raise to hold, one per model. These are distinct from the two canceled cuts in Table~\ref{tab:directions}.

\textbf{Extra checks.} In five Qwen cases and one SmolLM2 case, correction moved a predicted decrease into the neutral interval. The checks had already blocked a raise. Without them, the raw forecast triggered a raise that correction prevented. These six cases explain the change from 92\% to 100\%.

\subsection{Which decision came first?}

We counted a crossing as following a raise only if the original controller had raised the multiplier at a strictly earlier recorded step in the same run. Of the 75 eligible crossings, 73 followed a raise (32 of 33 for Qwen and 41 of 42 for SmolLM2). The forecasts led to different choices at 68 of those 73 crossings and at one of the two remaining crossings. The latter group is too small to support a comparison of response rates.

Among runs with a disagreement, the first raise preceded the first disagreement in 20 of 20 Qwen runs and 21 of 22 SmolLM2 runs. Counting all disagreements, 28 of 28 for Qwen and 40 of 41 for SmolLM2 followed a raise.

The earliest of the 69 disagreements occurred at step 41 in a SmolLM2 Sports run at $2\times$ (seed 31044). This was the only run in which the first disagreement came before a raise. The first raise came at step 161. Only the two later disagreements, at steps 162 and 181, followed a raise.

\clearpage
\section{When does a larger multiplier change the applied rate?}\label{app:cap}

\subsection{Compare a raise with a hold}

All 53 raises took the multiplier from 1 to $\exp(0.22)\approx1.246$ until the next measurement at step 21.

At steps three to five the recorded proposal $\tilde\eta_t$ implies RMS movement $v_t$. Holding scales both by $r=\exp(-0.22)$. Until the first difference, both choices share the direction and RMS limit $B_t$.
\[
  \eta_t^{\rm raise}=\tilde\eta_t\min(1,B_t/v_t),\qquad
  \eta_t^{\rm hold}=r\tilde\eta_t\min(1,B_t/(r v_t)).
\]
Both rates coincide when $r v_t\geq B_t$. We verified the raised rate against the log and stopped at the first gap above $10^{-10}$ or at step five. After a difference, directions could diverge.

Table~\ref{tab:rateeffects} uses $100(\eta_3^{\rm raise}/\eta_3^{\rm hold}-1)$, with zero for equal rates at step three, including delayed effects.

Within each of 30 model--topic--seed groups we verified identical initialization and data hashes across rates. Panel B includes only groups with raises at all three rates. These are existing runs.

\begin{table}[!htb]\centering
\caption{When raises first affected the applied rate (A) and the mean percentage increase over holding at step three, including zeros (B).}\label{tab:capsteps}\par\smallskip
\arr{1.05}
\begin{tabular*}{\linewidth}{@{\extracolsep{\fill}}lrrrrr@{}}
\toprule
\multicolumn{6}{@{}l}{\textbf{A. Timing across all early raises}}\\
Model & Raises & Step 3 & Step 4 & Step 5 & Equal through step 5\\\midrule
Qwen2.5-1.5B & 21 & 12 & 0 & 1 & 8\\
SmolLM2-1.7B & 32 & 17 & 3 & 0 & 12\\
\midrule
Both models & 53 & 29 & 3 & 1 & 20\\
\bottomrule
\etab
\smallskip
\arr{1.12}
\begin{tabular*}{\linewidth}{@{\extracolsep{\fill}}lrrrr@{}}
\toprule
\multicolumn{5}{@{}l}{\textbf{B. Mean increase in the applied rate in matched groups}}\\
Model & Groups & Half nominal & Nominal & Twice nominal\\\midrule
Qwen2.5-1.5B & 7 & 24.61\% & 2.15\% & 0.00\%\\
SmolLM2-1.7B & 10 & 24.61\% & 2.53\% & 0.00\%\\
\midrule
Both models & 17 & 24.61\% & 2.37\% & 0.00\%\\
\bottomrule
\etab
\end{table}

\subsection{A raise after step two first matters at step five}

For Qwen2.5-1.5B on Sports (seed 31045, nominal rate), both proposals reached the cap at steps three and four. Only the raised proposal reached it at step five.

\begin{table}[!htb]\centering
\caption{Learning rates in units of $10^{-6}$. The recorded raise increases the proposed rate by 24.61\% over the calculated hold at each step. The cap keeps the applied rates equal through step 4.}\label{tab:capexample}\par\smallskip
\arr{1.05}
\begin{tabular*}{\linewidth}{@{\extracolsep{\fill}}lrrrr@{}}
\toprule
Update & Proposed (raise) & Proposed (hold) & Applied (raise) & Applied (hold)\\\midrule
Step 3 & 1038.54 & 833.45 & 822.77 & 822.77\\
Step 4 & 978.10 & 784.95 & 783.56 & 783.56\\
Step 5 & 924.52 & 741.94 & 747.16 & 741.94\\
\bottomrule
\etab
\end{table}

Rates can diverge later. We did not train a second model with raises disabled.
\clearpage
\section{Paired follow-up on the two larger models}\label{app:follow}

The planned estimates use five seed means per model. The breakdowns by starting rate and forecast accuracy describe patterns within these same runs. Each panel scores a different sample of text.

\subsection{What was fixed before training the raw controller?}

Before seeing any raw outcome, we fixed the pairs, corrected result hashes, first-disagreement predictions, order, endpoints and analysis locally. Corrected outcomes were already known. There was no external preregistration. All 90 raw runs finished without failures, retries or exclusions.

Only the forecast used for the decision changed. Both arms retained monitoring, error histories, reliability tests and safety checks. We matched configurations, initial adapter hashes, training and monitoring block hashes, baseline scores and caps.

We compared logged fields through the first different decision, excluding the tested forecast and fields expressing that decision. All 14,084 shared updates and 925 shared post-update checkpoints passed, including adapter hashes and panel scores. The audit cannot verify unrecorded weights.

\begin{table}[!htb]\centering
\caption{First disagreement and final loss. W/T/L counts wins, ties and losses for correction. Each pair enters one row. We combine counts across models but keep their losses separate.}\label{tab:first90}\par\medskip
\arr{1.12}
\begin{tabular*}{\linewidth}{@{\extracolsep{\fill}}lrrrrrr@{}}
\toprule
&\multicolumn{2}{c}{Qwen2.5-1.5B}&\multicolumn{2}{c}{SmolLM2-1.7B}&\multicolumn{2}{c}{Both}\\
\cmidrule(lr){2-3}\cmidrule(lr){4-5}\cmidrule(lr){6-7}
Corrected forecast & Pairs & W/T/L & Pairs & W/T/L & Pairs & W/T/L\\\midrule
Smaller error & 8 & 7/0/1 & 7 & 5/0/2 & 15 & 12/0/3\\
Larger error & 12 & 6/0/6 & 15 & 13/0/2 & 27 & 19/0/8\\
No disagreement & 25 & 0/25/0 & 23 & 0/23/0 & 48 & 0/48/0\\
\bottomrule
\etab
\end{table}

Among the 31 primary-panel wins, 19 followed a larger forecast error at the first disagreement (61.29\%). To ask how often each group won, we need different denominators. Correction won 19 of 27 pairs with a larger error (70.37\%) and 12 of 15 with a smaller error (80\%). Together these give 31 wins in 42 divergent pairs (73.81\%).

In Qwen, the first different multiplier was smaller in 19 pairs (12 wins, seven losses, mean gain $+0.000769$) and larger in one (gain $+0.001938$). All 22 SmolLM2 differences began with a smaller multiplier (18 wins, four losses, mean gain $+0.008832$).

\subsection{How uncertain are the estimates?}

For each model we averaged the nine paired differences per seed at step 200, then averaged the five seed means. Student's $t$ intervals use four degrees of freedom and the sample standard deviation of seed means divided by $\sqrt{5}$. The 97.5\% intervals in Table~\ref{tab:rawmain} adjust for two models by Bonferroni. No equivalence margin was specified.

\begin{table}[!htb]\centering
\caption{Unadjusted 95\% intervals for mean paired gain. The bootstrap resamples whole seeds with replacement 20,000 times (random seed 31090).}\label{tab:rawci}\par\medskip
\arr{1.1}
\begin{tabular*}{\linewidth}{@{\extracolsep{\fill}}lrr@{}}
\toprule
Model & Student $t$ & Percentile bootstrap\\\midrule
Qwen2.5-1.5B & $[-0.001264,+0.002000]$ & $[-0.000562,+0.001529]$\\
SmolLM2-1.7B & $[-0.000221,+0.008857]$ & $[+0.002302,+0.007588]$\\
\bottomrule
\etab
\end{table}

All five SmolLM2 seed means favor correction. Resampling only those seeds necessarily gives a positive bootstrap interval. With five seeds and shared panels, the planned $t$ intervals remain primary.

\clearpage
\subsection{Where did the gains occur?}

\begin{table}[!htb]\centering
\caption{Primary NLL gain by seed (nine pairs per model), topic and starting rate (15 each). Each block uses the same 45 pairs per model. Nominal rates differ by model.}\label{tab:rawcells}\par\medskip
\arr{1.10}
\begin{tabular*}{\linewidth}{@{\extracolsep{\fill}}lrrrr@{}}
\toprule
&\multicolumn{2}{c}{Qwen2.5-1.5B}&\multicolumn{2}{c}{SmolLM2-1.7B}\\
\cmidrule(lr){2-3}\cmidrule(lr){4-5}
Group & Gain & W/T/L & Gain & W/T/L\\\midrule
31041 & $-0.000166$ & 3/5/1 & $+0.010737$ & 5/4/0\\
31042 & $+0.000071$ & 3/3/3 & $+0.003273$ & 4/3/2\\
31043 & $+0.002500$ & 4/5/0 & $+0.003435$ & 5/4/0\\
31044 & $-0.001038$ & 0/7/2 & $+0.002455$ & 2/7/0\\
31045 & $+0.000472$ & 3/5/1 & $+0.001690$ & 2/5/2\\
\midrule
Business & $+0.000626$ & 5/9/1 & $+0.003223$ & 6/6/3\\
Sports & $+0.001035$ & 5/8/2 & $+0.003170$ & 6/8/1\\
World & $-0.000558$ & 3/8/4 & $+0.006561$ & 6/9/0\\
\midrule
$0.5\times$ & $+0.000712$ & 5/10/0 & $+0.000563$ & 3/10/2\\
$1\times$ & $-0.000614$ & 2/9/4 & $+0.000814$ & 5/9/1\\
$2\times$ & $+0.001005$ & 6/6/3 & $+0.011576$ & 10/4/1\\
\bottomrule
\etab
\end{table}

\textbf{Starting rates.} SmolLM2 gained most at $2\times$ (ten wins, four ties, one loss). All five seed means were positive. These 15 pairs accounted for 89.37\% of the total gain across all 45 SmolLM2 pairs.

\textbf{Sensitivity.} The largest Qwen difference was $+0.012658$ (Sports, 31043, $2\times$). Omitting it left a mean of $+0.000088$ across 44 pairs, or $+0.000114$ with equal seed weights. Leaving out one seed at a time gave $[-0.000165,+0.000719]$. Omitting one topic gave $[+0.000034,+0.000831]$.

The largest SmolLM2 difference was $+0.053621$ (World, 31041, $2\times$). Omitting it left $+0.003197$, or $+0.003246$ with equal seed weights. Omitting one seed gave $[+0.002713,+0.004975]$ and omitting one topic gave $[+0.003197,+0.004892]$. All main estimates retain every pair.

\textbf{Other outcomes.} Secondary NLL fell from 2.956363 to 2.955077 on Qwen and from 2.756744 to 2.752024 on SmolLM2. The mean within-group range in primary NLL fell from 0.017267 to 0.016494 and from 0.035160 to 0.026326, respectively. Neither arm breached the reference limit through step five or at step 200. The only observed breach was shared at step 100. The largest SmolLM2 reference change was $-0.0142\%$.

\subsection{What did the comparison cost?}

\begin{table}[!htb]\centering
\caption{Total seconds and peak memory (GiB) over 45 runs per arm. Path time includes training, scoring and other work. Separate sessions preclude attributing timing differences to correction.}\label{tab:rawcost}\par\medskip
\arr{1.12}
\begin{tabular*}{\linewidth}{@{\extracolsep{\fill}}llrrrr@{}}
\toprule
Model & Controller & Loop & Scoring & Path & Allocated / reserved\\\midrule
Qwen2.5-1.5B & Raw &486.52&263.48&782.66&2.95 / 7.62\\
& Corrected &544.68&299.50&878.20&2.95 / 7.62\\
SmolLM2-1.7B & Raw &518.36&288.58&844.59&3.30 / 5.86\\
& Corrected &548.81&310.39&897.13&3.30 / 5.86\\\bottomrule
\etab
\end{table}

The 90 raw runs took about 28 minutes on one RTX 5090 Laptop GPU and added 18,000 updates, 1,800 monitored decisions, 990 snapshots and 1,980 post-update reference checks.

\clearpage
\subsection{Did the same pairs improve on both evaluation panels?}\label{app:panels}

We compared final loss on two held-out panels per topic (40 and 32 blocks). The analysis is exploratory.

\begin{table}[!htb]\centering
\caption{Outcomes by change in forecast error at first disagreement. Both panels favor correction in \emph{Both}, the raw forecast in \emph{Neither}. Ties are exact on both panels.}\label{tab:panels}\par\medskip
\arr{1.03}
\begin{tabular*}{\linewidth}{@{\extracolsep{\fill}}lrrrrrrr@{}}
\toprule
First difference & Start & Pairs & Both & Primary only & Secondary only & Neither & Tied\\
\midrule
Larger error & $0.5\times$ & 4 & 3 & 0 & 0 & 1 & 0\\
 & $1\times$ & 9 & 1 & 3 & 3 & 2 & 0\\
 & $2\times$ & 14 & 12 & 0 & 1 & 1 & 0\\
 & All & 27 & 16 & 3 & 4 & 4 & 0\\
\midrule
Smaller error & $0.5\times$ & 6 & 3 & 2 & 0 & 1 & 0\\
 & $1\times$ & 3 & 1 & 2 & 0 & 0 & 0\\
 & $2\times$ & 6 & 4 & 0 & 0 & 2 & 0\\
 & All & 15 & 8 & 4 & 0 & 3 & 0\\
\midrule
No split & All & 48 & 0 & 0 & 0 & 0 & 48\\
\midrule
All pairs & All & 90 & 24 & 7 & 4 & 7 & 48\\
\bottomrule
\etab
\end{table}

\textbf{Which pairs improved?} At twice the nominal rate, both panels favored correction in 6 of 9 divergent Qwen pairs and 10 of 11 divergent SmolLM2 pairs. At the nominal rate the count was 1 of 6 for each model.

\textbf{Who diverged at both rates?} We matched all 30 groups by model, seed, topic, initialization and text. Only seven diverged at both rates. Two gained on both panels at both rates, four only at the doubled rate and one at neither. Thus 16 of 20 and 2 of 12 describe partially overlapping groups.

\textbf{Why are there two counts of 16?} Of 27 pairs with worse forecasts, 19 improved on the primary panel, 20 on the secondary and 16 on both. Twelve of those 16 started at twice the nominal rate (five Qwen and seven SmolLM2). Four more pairs at that rate improved on both panels after better forecasts.

\textbf{What changed immediately?} In all 27 pairs with worse forecasts, correction cut the multiplier. The next rate fell by 22.12\% versus holding (25 pairs) or 37.50\% versus raising (two pairs).

\subsection{How sensitive are the counts to the size of the gain?}\label{app:mag}

A tiny loss reduction and a large one each count as one gain in the main tally. Here we repeat the count with three stricter cutoffs chosen after seeing the results. They show how sensitive the counts are to gain size. We did not establish a minimum practically useful gain.

\begin{table}[!htb]\centering
\caption{Counts out of 30 pairs per rate. The absolute difference in final loss must exceed the cutoff on both panels in the same direction (nats per token).}\label{tab:mag}\par\medskip
\arr{1.05}
\begin{tabular*}{\linewidth}{@{\extracolsep{\fill}}lrrrrrrrr@{}}
\toprule
&\multicolumn{4}{c}{Lower loss with correction}&\multicolumn{4}{c}{Higher loss with correction}\\
\cmidrule(lr){2-5}\cmidrule(l){6-9}
Start & $>0$ & $>0.001$ & $>0.005$ & $>0.010$ & $>0$ & $>0.001$ & $>0.005$ & $>0.010$\\
\midrule
$0.5\times$ & 6 & 4 & 1 & 0 & 2 & 2 & 0 & 0\\
$1\times$ & 2 & 0 & 0 & 0 & 2 & 1 & 0 & 0\\
$2\times$ & 16 & 13 & 10 & 7 & 3 & 1 & 0 & 0\\
\bottomrule
\etab
\end{table}

At twice the nominal rate, all seven gains above 0.010 on both panels came from SmolLM2. Median primary gain was 0.01028 for SmolLM2 and zero for Qwen (15 pairs each). These comparisons reuse the same five seeds and two panels. Table~\ref{tab:rawmain}A gives the planned estimates of average gain.

\clearpage
\section{How does the forecast comparison depend on the scoring window?}\label{app:outcomes}

\textbf{Pairing and scoring.} We use the 45 main pairs in Study II and the 90 follow-up pairs in Study III. For each pair, let $S$ contain the monitored steps we score. On the corrected run, we compare the raw forecast $p_t$ and corrected forecast $\widehat y_t$ against the same observed change $y_t$. Define
\[
 D(S)=\frac{1}{|S|}\sum_{t\in S}\bigl(|p_t-y_t|-|\widehat y_t-y_t|\bigr).
\]
Positive $D(S)$ means correction lowered mean absolute forecast error. Negative $D(S)$ means it raised error. No pair had $D(S)=0$ under either window. For both windows, a gain means the corrected run had strictly lower primary NLL than its raw counterpart at step 200.

\textbf{Two windows.} The full window includes all 20 measurements. The shared window ends at the first different multiplier choice, including the observation that prompted it. The choice first affects the next update. If choices never differ, both windows include all 20 measurements. We checked that the raw predictions and observed changes agree across the runs up to and including that decision.

\begin{table}[!htb]\centering
\caption{Exploratory counts for the same 135 pairs under two scoring windows. Error compares the corrected forecast with the raw forecast. Lower, tied and higher refer to the corrected run's final primary loss. The last column divides the lower count by all pairs in that row.}\label{tab:outcomes}\par\medskip
\arr{1.07}
\begin{tabular*}{\linewidth}{@{\extracolsep{\fill}}llrrrrr@{}}
\toprule
Model & Forecast error & Pairs & Lower & Tied & Higher & Lower (\%)\\
\midrule\multicolumn{7}{@{}l}{\textbf{A. All monitored steps}}\\
Qwen2.5-0.5B & Lower & 40 & 10 & 26 & 4 & 25.00\\
 & Higher & 5 & 0 & 2 & 3 & 0.00\\
Qwen2.5-1.5B & Lower & 33 & 12 & 18 & 3 & 36.36\\
 & Higher & 12 & 1 & 7 & 4 & 8.33\\
SmolLM2-1.7B & Lower & 12 & 4 & 5 & 3 & 33.33\\
 & Higher & 33 & 14 & 18 & 1 & 42.42\\
\midrule
Pooled & Lower & 85 & 26 & 49 & 10 & 30.59\\
 & Higher & 50 & 15 & 27 & 8 & 30.00\\
\midrule\multicolumn{7}{@{}l}{\textbf{B. Shared history through the first different decision}}\\
Qwen2.5-0.5B & Lower & 40 & 10 & 26 & 4 & 25.00\\
 & Higher & 5 & 0 & 2 & 3 & 0.00\\
Qwen2.5-1.5B & Lower & 34 & 12 & 18 & 4 & 35.29\\
 & Higher & 11 & 1 & 7 & 3 & 9.09\\
SmolLM2-1.7B & Lower & 16 & 8 & 5 & 3 & 50.00\\
 & Higher & 29 & 10 & 18 & 1 & 34.48\\
\midrule
Pooled & Lower & 90 & 30 & 49 & 11 & 33.33\\
 & Higher & 45 & 11 & 27 & 7 & 24.44\\
\bottomrule
\etab
\end{table}

\textbf{What changed?} Restricting the window moved five pairs from higher to lower forecast error. Four finished with lower primary loss and one with higher loss. The fraction with lower loss thus changed from $26/85$ to $30/90$ in one group and from $15/50$ to $11/45$ in the other. The 41 gains, 76 ties and 18 losses stayed fixed.

\textbf{Weighting.} For each forecast group we also averaged the three model fractions before rounding. For example, $(10/40+12/33+4/12)/3=31.57\%$ to two decimals. The corresponding higher-error average was 16.92\%. The shared window gives 36.76\% and 14.52\% under equal model weights.

These comparisons are retrospective. The time of disagreement determines the length of the shared window. Pairs reuse seeds, and model groups differ in study conditions. Neither weighting scheme makes forecast accuracy a randomized treatment. The planned seed-level estimates remain in Table~\ref{tab:rawmain}.

\clearpage
\section{Which forecast changes are needed to reproduce a run?}\label{app:switch}

\subsection{What can two endpoints identify?}

Section~\ref{sec:proof} gives the minimum set $S$ of forecast changes for a corrected run. For each such change, imagine continuing with raw feedback from the resulting state. With just one switch, the two runs supply the outcomes after both actions. This follows directly by applying Proposition~\ref{prop:set} to $A=S$.

\textbf{Why more switches matter.} Let $V_i(x)$ be terminal loss from state $x$ under raw feedback and $Q_i(x,u)$ the same loss after choosing $u$ once and then using raw feedback. The finite-horizon form of the performance difference identity \citep{trpo} gives
\[
 J_{\rm corrected}-J_{\rm raw}
  =\sum_{i\in S}\left[Q_i(x_i^C,C_i(x_i^C))-V_i(x_i^C)\right].
\]
Indeed, each first term is $V_{i+1}(x_{i+1}^C)$, with the terminal value equal to final loss. Summing over all $i$ telescopes, and terms outside $S$ vanish. When several terms remain, the two runs reveal their sum but generally cannot separate them.

\subsection{When can a smaller step hurt?}

If $p<\tau<y$, move toward the truth along $z(a)=p+a(y-p)$, $0\le a\le1$. Absolute error falls as $(1-a)(y-p)$, whereas the final loss under the conditions of Section~\ref{sec:switch} is
\[
 J(a)=J_H+(J_C-J_H)\,{\bf 1}\{a>(\tau-p)/(y-p)\}.
\]
For $J_C>J_H$, an arbitrarily small improvement across the threshold incurs the same positive loss gap. Section~\ref{sec:geometry} gives a sufficient condition for that gap without using the observed outcomes.

\clearpage
\subsection{A sufficient condition from loss geometry}\label{sec:geometry}

Fix the next direction and rates $0\le c<h$ after cutting or holding. Suppose the rate captures all consequences of this action, including any memory, through a differentiable continuation loss $F$ with $F(c)=J_C$ and $F(h)=J_H$. If $F'(0)=-g$ and $F'$ is $K$-Lipschitz on $[0,h]$, then $F'(s)\le -g+Ks$. Consequently
\[
 J_C-J_H=-\int_c^h F'(s)\,ds\ \ge\ (h-c)\bigl[g-K(h+c)/2\bigr].
\]
Thus $g>K(h+c)/2$ suffices for harm. For $F(\eta)=F(0)-g\eta+K\eta^2/2$ with $K>0$, the bound is exact. The optimal rate lies above the midpoint when the cut hurts. For one remaining update, $F(\eta)=L(\theta-\eta d)$ for validation loss $L$. Later thresholds can break smoothness. We did not estimate this curvature in the runs, and Proposition~\ref{prop:set} needs no smoothness.

\subsection{Matched evidence and an exact forecast at one decision}

We reconstructed 5,400 decisions on 270 runs. On the 135 corrected paths, the counts with zero through four switches were 76, 35, 17, 6 and 1, respectively. These give 91 switches across 2,700 states. In 21 of the 35 pairs with one switch, the two observed runs chose different increments at multiple steps.

\begin{table}[!htb]\centering
\caption{Final primary NLL with correction compared with raw feedback. The first three rows overlap. The last two partition all 35 pairs with one switch by absolute error at that decision. Higher on both is a subset of higher.}\label{tab:switches}\par\medskip
\arr{1.10}
\begin{tabular*}{\linewidth}{@{\extracolsep{\fill}}lrrrrr@{}}
\toprule
Forecast comparison & Pairs & Lower & Tied & Higher & Higher on both\\
\midrule
Lower MAE on corrected path & 85 & 26 & 49 & 10 & 6\\
Lower MAE through first split & 90 & 30 & 49 & 11 & 6\\
Smaller error at first split & 27 & 21 & 0 & 6 & 5\\
\midrule
Smaller error at sole switch & 17 & 14 & 0 & 3 & 2\\
Larger error at sole switch & 18 & 10 & 0 & 8 & 4\\
\bottomrule
\etab
\end{table}

\textbf{What if the forecast were exact?} Substituting the observed change at the sole switch would have restored the raw action in all 18 pairs with larger error and in four of the 17 with smaller error. In the other 13 it would have selected the corrected action, with ten lower and three higher primary losses. This is a retrospective calculation.

\begin{table}[!htb]\centering
\caption{The three original reversals with one switch and lower error, all on Qwen2.5-0.5B. Error reduction is relative to the raw absolute error at that step. Gaps are corrected minus raw final NLL in nats per token, computed before rounding. Positive values mean worse performance.}\label{tab:reversals}\par\medskip
\arr{1.10}
\begin{tabular*}{\linewidth}{@{\extracolsep{\fill}}lrrrrrr@{}}
\toprule
Topic & Seed & Base rate & Step & Error reduction & Primary gap & Secondary gap\\
\midrule
Business & 30044 & $2\times$ & 22 & 48.21\% & $+0.002762$ & $+0.004095$\\
Business & 30045 & $1\times$ & 42 & 91.74\% & $+0.003172$ & $+0.000482$\\
Sports & 30043 & $0.5\times$ & 82 & 89.00\% & $+0.001134$ & $-0.004143$\\
\bottomrule
\etab
\end{table}

\textbf{How did the 18 cases vary by model?} With larger error, primary loss fell in 1 of 4 pairs on Qwen2.5-0.5B, 4 of 8 on Qwen2.5-1.5B and 5 of 6 on SmolLM2. Eight improved on both panels, six split and four worsened on both. With smaller error, the corresponding panel counts were eight, seven and two. These groups reuse seeds. Section~\ref{sec:gpu} reports separate hybrid runs.

\clearpage
\section{Hybrid training and direct interventions}\label{app:gpu}

\textbf{Design.} The follow-up comprised 51 runs of 200 updates (10,200 updates), all on Qwen2.5-0.5B. The six cases in Section~\ref{sec:gpu} were selected after seeing the original results. We recorded the steps and four policies locally before the 24 runs. The remaining 27 runs were exploratory. These runs reuse seeds and examples, so we keep them out of the original estimates.

\textbf{Matching.} The archived runs used Linux under WSL2 and PyTorch 2.11.0. The repeat used native Windows and PyTorch 2.8.0, both with CUDA 12.8. An initial setup run failed the adapter hash check and was excluded before comparison. Evaluating the initialization as $(2U-1)/\sqrt{896}$ with the scale rounded to FP32 restored the original hashes. The base weights, initial adapters, training blocks and monitor matched. The initial evaluation scores already differed, and none of the seven saved adapter hashes matched across environments for any of the twelve fixed-case baseline runs. We cannot isolate a particular software component as the cause.

\begin{table}[!htb]\centering
\caption{Six fixed steps. The first three were original reversals. In Windows both forecast substitutions at the archived step reproduced the raw run. We then forced a cut at that step and used raw feedback thereafter. Gaps are cut minus hold in final NLL, in nats per token. Old refers to the original primary gap.}\label{tab:forced}\par\medskip
\arr{1.06}
\begin{tabular*}{\linewidth}{@{\extracolsep{\fill}}lrrrrrrr@{}}
\toprule
Topic & Seed & Base & Step & Reliable & Old & Primary & Secondary\\
\midrule
Business &30044&$2\times$&22&Yes&$+0.002762$&$+0.003820$&$+0.002248$\\
Business &30045&$1\times$&42&No&$+0.003172$&$+0.004038$&$+0.001279$\\
Sports &30043&$0.5\times$&82&No&$+0.001134$&$-0.003285$&$-0.004853$\\
\midrule
Business &30042&$0.5\times$&161&Yes&$-0.006191$&$-0.002745$&$-0.003717$\\
Sports &30043&$1\times$&62&No&$-0.002670$&$-0.002780$&$+0.002134$\\
World &30043&$2\times$&121&Yes&$-0.000660$&$-0.000160$&$-0.000872$\\
\bottomrule
\etab
\end{table}

\textbf{Forcing the choice.} Six extra runs replaced the raw hold with $u=-0.25$, including its effect on memory. The primary gap had the original sign in five cases. Cutting hurt on both panels for both Business reversals. In the half-rate Sports case the cut now helped on both. This tests the action directly, bypassing the forecast rule at that step.

\textbf{Finding the switches again.} We included all nine original 0.5B pairs with a closer forecast at their sole switch. We added six baseline runs for the other three pairs and nine half-strength runs. Each half-strength run reproduced its Windows raw partner. Six pairs had no new switch. For each of the other three we trained two more policies, one using correction only on the new set $S$, the other using the observed change only at its first member. Both used raw forecasts elsewhere.

\begin{table}[!htb]\centering
\caption{The three divergent Windows pairs. Minimal correction matched all actions, rates, adapter hashes and scores of full correction. Exact gives the path matched using the observed change at the first switch. Gaps are full minus raw.}\label{tab:local}\par\medskip
\arr{1.06}
\begin{tabular*}{\linewidth}{@{\extracolsep{\fill}}lrrlrrl@{}}
\toprule
Topic & Seed & Base & New switch steps & Primary & Secondary & Exact\\
\midrule
Sports &30043&$1\times$&81&$+0.000202$&$+0.001837$&Corrected\\
Sports &30043&$2\times$&121, 142&$-0.001988$&$-0.003141$&Raw\\
World &30044&$2\times$&82, 122&$-0.006393$&$+0.003333$&Neither\\
\bottomrule
\etab
\end{table}

\end{document}